\documentclass{article}

\usepackage{iclr2027_conference,times}
\usepackage{algorithm}
\usepackage{algorithmic}
\usepackage{wrapfig}

\usepackage{amsmath,amsfonts,bm}

\def\eqref#1{equation~\ref{#1}}

\def\1{\bm{1}}

\DeclareMathAlphabet{\mathsfit}{\encodingdefault}{\sfdefault}{m}{sl}
\SetMathAlphabet{\mathsfit}{bold}{\encodingdefault}{\sfdefault}{bx}{n}

\usepackage{xspace}
\usepackage{multirow}
\usepackage{lipsum}
\usepackage{colortbl}
\usepackage{graphicx}
\usepackage{siunitx}
\usepackage{duckuments}
\usepackage{pifont}
\usepackage{bm}
\usepackage{booktabs}
\usepackage{hyperref}
\usepackage{url}
\usepackage{cleveref}
\usepackage{nicematrix}

\usepackage{algorithmic}

\newcommand{\algcomment}[1]{\hfill{\footnotesize$\triangleright$~#1}}

\definecolor{LightGray}{gray}{1}
\definecolor{lightgray}{gray}{0.95}
\definecolor{midgray}{gray}{0.55}
\definecolor{steelblue}{HTML}{4D82B7}
\definecolor{davysgrey}{rgb}{0.33, 0.33, 0.33}
\definecolor{LightCyan}{rgb}{0.88,1,1}
\definecolor{LightGold}{HTML}{F3E2C5}
\definecolor{AngelRow}{HTML}{FFFDD0}
\definecolor{ao(english)}{rgb}{0.0, 0.5, 0.0}
\definecolor{lightsalmon}{rgb}{1.0, 0.63, 0.48}
\definecolor{tabgreen}{HTML}{2CA02C}
\definecolor{newgreen}{HTML}{CCE0AC}
\definecolor{newblue}{HTML}{6bc5ff}
\newcommand{\ourcolor}{newblue!20}

\newcommand{\red}[1]{\textcolor{red}{#1}}

\newcommand{\dgreen}[1]{\textcolor{ao(english)}{#1}}

\newcommand{\cmark}{\ding{51}}%
\newcommand{\greencmark}{\dgreen{\cmark}}
\newcommand{\xmark}{\ding{55}}%
\newcommand{\redxmark}{\red{\xmark}}

\crefname{section}{Sec.}{Secs.}
\crefname{table}{Tab.}{Tabs.}
\crefname{figure}{Fig.}{Figs.}
\crefname{equation}{Eq.}{Eqs.}

\newcommand{\ourrow}{\rowcolor{\ourcolor}[\dimexpr\tabcolsep+0.1pt\relax]}
\newcommand{\ourcell}[1]{\cellcolor{newblue!20}#1}

\makeatletter
\DeclareRobustCommand\onedot{\futurelet\@let@token\@onedot}
\def\@onedot{\ifx\@let@token.\else.\null\fi\xspace}

\def\eg{\emph{e.g}\onedot}

\makeatother

\usepackage{array}
\newcommand{\PreserveBackslash}[1]{\let\temp=\\#1\let\\=\temp}
\newcolumntype{C}[1]{>{\PreserveBackslash\centering}p{#1}}
\newcolumntype{R}[1]{>{\PreserveBackslash\raggedleft}p{#1}}
\newcolumntype{L}[1]{>{\PreserveBackslash\raggedright}p{#1}}
\newcolumntype{Y}{>{\centering\arraybackslash}X}

\newcommand{\plus}{\texttt{+}}

\newcommand{\deltapos}[1]{\textcolor{green!60!black}{\scriptsize{(\plus#1)}}}
\newcommand{\deltazero}[0]{\textcolor{black}{\scriptsize{(\plus0.00)}}}

\definecolor{MaterialRed}{HTML}{D32F2F}        
\definecolor{MaterialBlue}{HTML}{1976D2}       
\definecolor{MaterialGreen}{HTML}{388E3C}      
\definecolor{MaterialOrange}{HTML}{F57C00}     
\definecolor{MaterialPurple}{HTML}{7B1FA2}     
\definecolor{MaterialTeal}{HTML}{00796B}       
\definecolor{MaterialIndigo}{HTML}{303F9F}     
\definecolor{MaterialBrown}{HTML}{5D4037}      

\title{OTLA: Weighted Layer Alignment via Optimal Transport for Model Transfer Across Depths}

\author{%
Lorenzo Benedetti$^{1}$\thanks{Equal Contribution. \texttt{lorenzo.benedetti1@unifi.it, simone.magistri@unifi.it}} \quad
Simone Magistri$^{1,2\ *}$ \quad
\textbf{Aniello Panariello}$^{3}$ \quad
\textbf{Filippo Rinaldi}$^{3}$ \\
\textbf{Angelo Porrello}$^{3}$ \quad
\textbf{Simone Calderara}$^{3}$ \quad
\textbf{Andrew D. Bagdanov}$^{1}$ \\ \\
$^{1}$Media Integration and Communication Center (MICC), University of Florence, Italy \\
$^{2}$IDEAS Research Institute, Warsaw, Poland \quad
\\
$^{3}$AImageLab, University of Modena and Reggio Emilia, Italy
}

\newcommand{\otla}{OTLA}
\newcommand{\cka}{\operatorname{CKA}}
\newcommand{\KLD}{\operatorname{KL}}
\newcommand{\minisection}[1]{\vspace{0pt} \noindent {\bf #1}}
\usepackage[title]{appendix}
\crefname{appendix}{Appendix}{Appendices}
\Crefname{appendix}{Appendix}{Appendices}

\iclrfinalcopy
\begin{document}

\maketitle

\begin{abstract}
Task vectors encode task-specific adaptations as layer-wise differences between fine-tuned and pre-trained model weights. Existing re-basin methods transfer task vectors from a source to a target architecture by aligning layer representations, but rely on predefined layer correspondences when model depths differ. To relax this constraint, we extend these methods with a weighted formulation that assigns correspondence weights between source and target layers. For each target layer, these weights combine representations from different source layers for alignment and their corresponding layer-wise task vectors for transfer. To jointly estimate these weights, we propose Optimal Transport Layer Alignment (OTLA), a training-free method that casts layer correspondence estimation as a relaxed optimal transport problem. Using a small unlabeled calibration set, OTLA defines a transport cost combining representational dissimilarity using Centered Kernel Alignment with a relative-depth prior. Relaxed marginal constraints allow unequal contributions across source and target layers. Our approach supports expansion and compression across model depths in vision and language models without source architecture modification or additional fine-tuning. Across eight vision tasks, three Vision Transformer scales, and both model expansion and compression, OTLA achieves the highest average accuracy when integrated into existing re-basin methods. On Qwen2.5, it improves all four IFEval metrics in both expansion and compression. Code is publicly available at \url{https://github.com/lorenzo-27/otla-rebasin}.
\end{abstract}

\section{Introduction}
\label{sec:intro}

Pre-trained model families offer a range of sizes for different computational budgets, yet task-specific adaptation is typically tied to a single member of the family. Task vectors, defined as the difference between fine-tuned and pre-trained parameters, provide a natural representation of reusable expertise~\citep{ilharco2023editing}, but they cannot be directly transferred to larger or smaller counterparts, even within the same Transformer family~\citep{dosovitskiy2021an,raffel2020exploring}. Enabling such transfer would eliminate the need for repeated fine-tuning as deployment requirements evolve, for example when switching to a smaller model to reduce memory use or latency, or to a larger model when additional compute becomes available. Achieving this requires answering two complementary questions: \emph{how} should the source update be represented in the target model, and \emph{which} source layers should contribute to each target layer?
 
\begin{figure}[t]
  \centering  \includegraphics[width=1\linewidth]{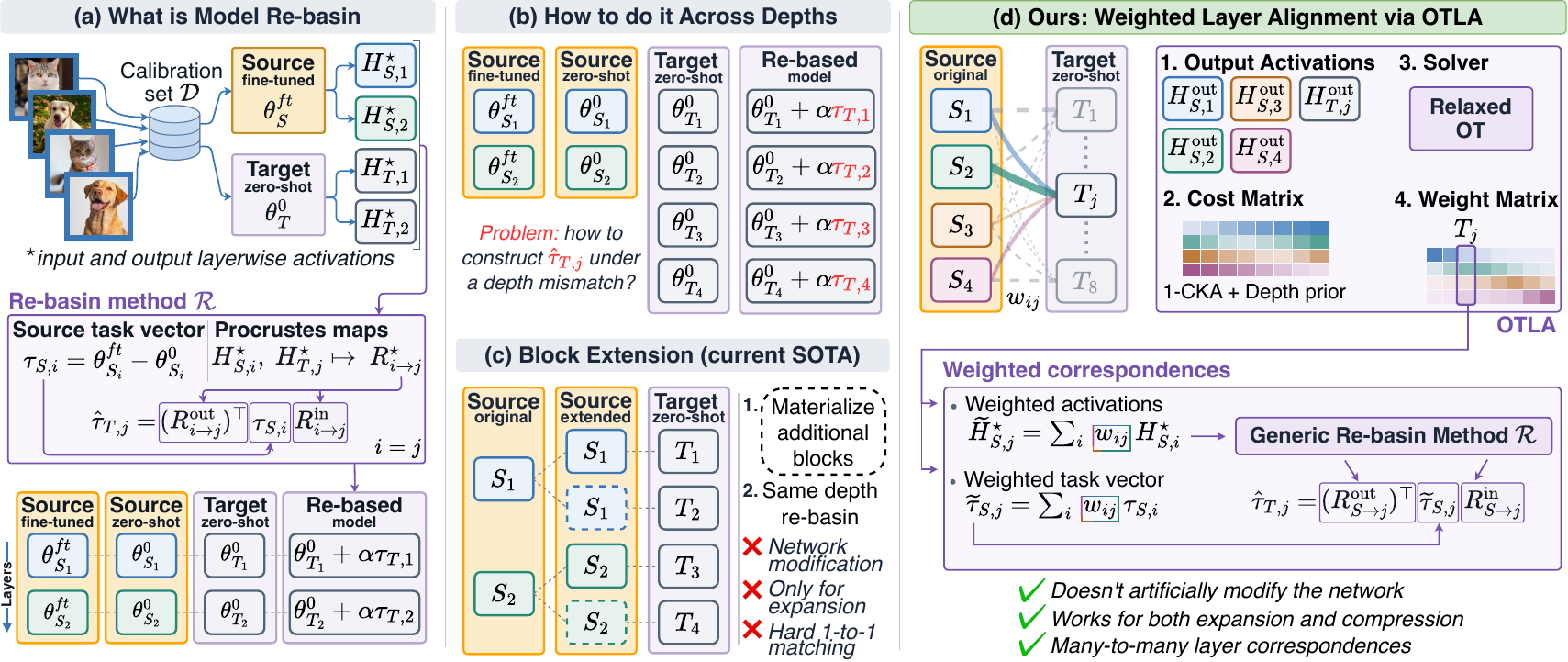}
  \caption{\textbf{Overview of task vector re-basin}. (a) Re-basin methods $\mathcal{R}$ transfer task vectors $\tau_{S,j}$ across architectures by aligning source and target activations $H^{\star}_{S,j}$ and $H^{\star}_{T,j}$ (e.g., via Procrustes) on a calibration set $\mathcal{D}$, typically assuming one-to-one layer correspondences. (b--c) When depths differ, which source layers should contribute to each target layer? Block Extension~\citep{rinaldi2026transporting} inserts additional source transformer blocks to enforce one-to-one alignment, thereby altering source activations and supporting only expansion. (d) We introduce weighted layer correspondences, where $w_{ij}$ quantifies the contribution of source layer $S_i$ to target layer $T_j$ for both activation alignment and task vector transfer. Our method, Optimal Transport Layer Alignment (OTLA), jointly estimates these weights within each layer type via relaxed optimal transport, combining CKA similarity and relative depth. This enables many-to-many correspondences and transfer to both deeper and shallower models using activations from the original source model.}
  \label{fig:otla-overview}
\end{figure}

Recent work has made substantial progress on the first question. While permutation-based re-basin methods align models with the same architecture into a common parameter-space basin~\citep{ainsworth2023git}, Theseus~\citep{rinaldi2026transporting} and BiCo~\citep{son2026bico} transport a source task vector to a target model with different feature dimensions without additional training. Both methods estimate layer-wise transformations from calibration data by solving orthogonal Procrustes problems. These transformations then map each source layer's task vector into the corresponding target layer's parameter space (see Fig.\ref{fig:otla-overview} (a)). However, these transformations assume that the source layer corresponding to each target layer is unique and already known.  When model depths coincide, layer positions provide a natural one-to-one correspondence~\citep{ainsworth2023git}.

When model \emph{depths} differ, it is unclear how to construct the task vector for each target layer  (see Fig.\ref{fig:otla-overview}(b)). Prior work imposes a layer correspondence via a depth-based heuristic like Block Extension~\citep{rinaldi2026transporting}, which interpolates the source Transformer blocks until source and target have the same depth. Transferring from a 12-block ViT-B/16 to a 24-block ViT-L/14 first constructs a 24-block source model and subsequently aligns layers one-to-one (see \cref{fig:otla-overview}(c)). The choice of \emph{which} source layers contribute to each target layer is therefore fixed by relative depth before representation alignment.

This assumption is restrictive because similar representations do not necessarily occur at the same relative depth across models~\citep{kornblith2019similarity,nguyen2021do,NEURIPS2021_652cf383}. Consistent with this observation, recent work shows that a layer in a shallower network may correspond to multiple layers in a deeper one~\citep{shah2026representational}. These results motivate inferring layer correspondences directly from internal representations. For task vector re-basin, however, estimating such correspondences is only part of the problem. When multiple source layers contribute to a target layer, their contributions must be combined for both Procrustes alignment and task vector transport.

We therefore extend task vector re-basin with a weighted formulation that assigns \textit{correspondence weights} between source and target layers. For each target layer, these weights combine representations from different source layers for alignment and their corresponding layer-wise task vectors for transfer. Unlike Block Extension, this formulation supports both expansion and compression using activations extracted directly from the original source model (see \cref{fig:otla-overview}(d), bottom).

To determine these weights, we propose \emph{Optimal Transport Layer Alignment} (\otla{}), a training-free method for estimating layer correspondences across architectures  (see \cref{fig:otla-overview}(d), top). Matching target layers independently based on representation similarity can repeatedly favor the same source layers across different target depths. OTLA instead estimates correspondence weights jointly via an optimal transport problem whose cost combines representational dissimilarity using Centered Kernel Alignment (CKA) with a depth prior favoring matches between layers at similar relative depth. We adopt a \emph{relaxed} formulation that encourages assignments to be distributed across source and target layers without enforcing equal use of either. Our contributions are threefold:
\begin{itemize}
\item we introduce a weighted formulation of task vector re-basin that uses shared correspondence weights to combine source representations for alignment and source task vector updates for transport. Unlike Block Extension, this formulation supports both expansion and compression without modifying the source architecture;
\item we introduce \otla{}, a training-free layer-matching method that combines representational similarity and relative depth in its transport cost and relaxes source and target marginals to regularize layer usage; and
\item we integrate \otla{} into existing re-basin methods and show that, for both model expansion and compression in vision and language models, explicitly optimizing layer correspondence improves task vector transport without additional training or calibration data.
\end{itemize}

\section{Related Work}

\minisection{Model Re-Basin and Heterogeneous Alignment.}
Model merging treats task-specific updates as objects that can be composed in parameter space~\citep{ilharco2023editing,yadav2023tiesmerging,Gargiulo_2025_CVPR,marczak2025task,panariello2025accurate}.
Re-basin methods exploit parameter symmetries to align independently trained models, enabling update transfer, but assume compatible architectures~\citep{ainsworth2023git,rinaldi2025update}.
Beyond hard permutations, OT Fusion supports unequal model widths through neuron-level optimal transport~\citep{singh2020fusion}, while Transformer Fusion extends alignment to attention-based models~\citep{imfeld2024transformer}.
ZipIt! and PLeaS use feature correspondences for model fusion~\citep{stoica2024zipit,nasery2025pleas}.

Recent work addresses width and depth mismatches across architectures.
\citet{cui2026transport} learn feature- and layer-level optimal transport couplings to fuse heterogeneous LLM weights before post-fusion fine-tuning. GradFix transfers task vectors to models with different pre-training using target-model gradients to select compatible update coordinates~\citep{rinaldi2026gradient}. Theseus and BiCo transport task vectors across widths and use prescribed source-target layer correspondences for depth mismatch~\citep{rinaldi2026transporting,son2026bico}. We instead learn soft cross-depth correspondences for task vector transfer. These correspondences replace prescribed depth mappings in existing re-basin methods and jointly weight calibration signals and task vector blocks during transport.

\minisection{Representation Similarity Across Depth.} Tools include  CKA~\citep{kornblith2019similarity}, Procrustes metrics~\citep{williams2021generalized}, and OT-based soft matching~\citep{khosla2024soft, shah2026representational}.
Studies examine depth organization~\citep{NEURIPS2021_652cf383}, shared features across backbones~\citep{dravid2023rosetta,huh2024platonic}, and sensitivity to training objectives~\citep{ciernik2025objective}.
Model stitching tests functional compatibility between intermediate representations~\citep{bansal2021revisiting,csiszarik2021similarity}.
Adaptive layer matching supports distillation through OT or attention~\citep{li-etal-2020-bert,passban2021alpkd}. Our relaxed layer transport formulation combines CKA and a depth prior to transfer task updates without student training or neuron-level OT.

\section{Background and Motivation}
Let $\theta_S^0$ and $\theta_T^0$ be pre-trained source and target ViTs with $L_S$ and $L_T$ layers, and let $\theta_S^{\mathrm{ft}}$ be the source model $\theta_S^0$ fine-tuned on a downstream task. Its task vector~\citep{ilharco2023editing} is:
\begin{equation}
\tau_S = \theta_S^{\mathrm{ft}} - \theta_S^0.
\end{equation}
Re-basin methods map a source task vector $\tau_S$ into the target model's parameter space without fine-tuning, even when depth and width differ. The resulting update $\hat{\tau}_T$ yields the adapted model:
\begin{equation}
\label{eq:update}
\hat{\theta}_T^{\mathrm{ft}} = \theta_T^0 + \alpha_t \hat{\tau}_T,
\end{equation}
where $\alpha_t$ is selected on a validation set for each task $t$. In~\cref{sec:experimental-setup}, we show that this assumption  can be relaxed by using a global coefficient $\alpha$ independent of the downstream task.

\minisection{Orthogonal Procrustes for Re-basin.}
Theseus~\citep{rinaldi2026transporting} casts re-basin as a functional matching problem
over activations: given a calibration set, it aligns the source and target architectures by
solving an orthogonal Procrustes problem between their activations.

Fix a source layer $i$ and a target layer $j$, and let
$\star\in\{\mathrm{in},\mathrm{out}\}$ indicate the input or output activation of the layer.
Given a calibration set of $N$ samples, let
$H^\star_{S,i}\in\mathbb{R}^{N\times \ell_S\times d^\star_S}$ and
$H^\star_{T,j}\in\mathbb{R}^{N\times \ell_T\times d^\star_T}$
be the corresponding source and target activations, where
$\ell_S$ and $\ell_T$ are their token sequence lengths and
$d^\star_S$ and $d^\star_T$ their feature dimensions.
When $\ell_S \neq \ell_T$, Theseus first aligns the token dimension by reshaping
patch tokens onto their spatial grids and applying bilinear interpolation. The sample
and token dimensions are then flattened and the activations centered across observations, yielding
$H^\star_{S,i}\in\mathbb{R}^{m\times d^\star_S}$ and
$H^\star_{T,j}\in\mathbb{R}^{m\times d^\star_T}$
with a common number of observations $m=N\times \mathrm{max}(\ell_T, \ell_S)$.  

The alignment map $R^{\star}_{i \rightarrow j}\in\mathbb{R}^{d^{\star}_S \times d^{\star}_T}$ from $i$ to $j$ solves
\begin{equation}
R^{\star}_{i \rightarrow j}
=
\begin{cases}
\underset{R\,:\,RR^\top=I_{d^{\star}_S}}{\arg\min}\;
\bigl\|H^{\star}_{S,i}R - H^{\star}_{T,j}\bigr\|_F^2,
&  \text{if } d^{\star}_S\leq d^{\star}_T \quad \text{(expansion)},\\[4pt]
\underset{R\,:\,R^\top R=I_{d_T^{\star}}}{\arg\min}\;
\bigl\|H^{\star}_{T,j}R^\top - H^{\star}_{S,i}\bigr\|_F^2,
& \text{if } d^{\star}_S>d^{\star}_T \quad \text{(compression)},
\end{cases}
\label{eq:procrustes}
\end{equation}
where $I_n$ denotes the $n\times n$ identity matrix.
Writing the SVD of the cross-covariance matrix as
$(H^{\star}_{S,i})^\top H^{\star}_{T,j} = U^{\star}\Sigma^{\star}(V^{\star})^\top$, both cases yield $R^\star_{i\rightarrow j}=U^\star(V^\star)^\top$.
The two maps $R^{\mathrm{in}}_{i\rightarrow j}$ and $R^{\mathrm{out}}_{i\rightarrow j}$ then
transport the slice $\tau_{S,i}$ of the source task vector onto target layer $j$:
\begin{equation}
\hat{\tau}_{T,j}
=
\bigl(R^{\mathrm{out}}_{i\rightarrow j}\bigr)^\top
\tau_{S,i}\,
R^{\mathrm{in}}_{i\rightarrow j}.
\end{equation}
BiCo~\citep{son2026bico} adopts the same formulation but estimates the output map $R^{\mathrm{out}}_{i\rightarrow j}$ from
gradients with respect to the layer outputs rather than from the outputs themselves; the
two methods thus share an alignment framework and differ only in this choice of
representation.

\minisection{Handling Depth Mismatch in Model Re-basin.} Before computing activations and solving the Procrustes problems in \cref{eq:procrustes}, a correspondence between source layer $i$ and target layer $j$ must be established when the models differ in depth (\eg, from ViT-B/16 to ViT-L/14). Theseus~\citep{rinaldi2026transporting} uses a \textit{Block Extension} heuristic, duplicating source blocks via nearest-neighbor interpolation until source and target have the same depth, thereby enabling a one-to-one layer correspondence for solving \cref{eq:procrustes}. More recently, BiCo~\citep{son2026bico} adopted a nearest-depth layer-matching heuristic that supports both transfer directions.

However, Block Extension has several limitations. It supports only shallow-to-deep transfer, not the opposite direction. It also alters source model activations by artificially duplicating blocks, yielding suboptimal activations for the Procrustes problems. Moreover, it assumes one-to-one layer correspondences that may not hold across architectures. These limitations highlight a broader issue: re-basin across architectures with different depth requires deciding \emph{which} source layers should contribute to each target layer, yet existing approaches rely on predetermined depth-based heuristics.
 
\section{Optimal Transport Layer Alignment for Re-basin Across Different Depths}
\label{sec:method}

We formulate task vector re-basin across depths using weighted
layer correspondences and introduce \emph{Optimal Transport
Layer Alignment} (\otla{}) to jointly estimate them
via relaxed optimal transport.

\subsection{Weighted Layer Correspondences for Model Re-basin}
\label{sec:many-to-one-matching}
Rather than assigning each target layer to a single source layer, we represent its correspondence through normalized weights over source layers sharing the same computational role.

\minisection{Role-Constrained Weighted Layer Correspondences.} Transformer blocks contain repeated \textit{submodules} with distinct \textit{computational roles}, such as query, key, value, attention output and MLP projections. We restrict correspondences to submodules with the same role, as their activations are expected to be more comparable for \cref{eq:procrustes}. For each role $r$, let $\mathcal{S}_r\subseteq\{1,\ldots,L_S\}$ and $\mathcal{T}_r\subseteq\{1,\ldots,L_T\}$ denote the corresponding sets of source and target layers, indexed consecutively by increasing depth.

For each target layer $j \in \mathcal{T}_r$, we assign normalized weights $w_{ij}$ to source layers $i\in \mathcal{S}_r$:
\begin{equation}
\{w_{ij}\}_{i \in \mathcal{S}_r},
\qquad
w_{ij} \geq 0,
\qquad
\sum_{i \in \mathcal{S}_r} w_{ij} = 1.
\label{eq:matching-interface}
\end{equation}
Thus, these weights define a soft correspondence from multiple source layers performing the same role to target layer $j$.  A hard correspondence is recovered when one weight equals one and the rest are zero. In Section~\ref{sec:learning-correspondences} we describe how these weights are determined.

\minisection{Model Re-basin via Weighted Layer Correspondences.} For each target layer $j$,  we construct the corresponding weighted source activations, denoted by $\widetilde{H}^{\star}_{S,j}$:
 \begin{equation}
\widetilde{H}^{\mathrm{in}}_{S, j}
=
 \sum_{i\in\mathcal{S}_r}
 w_{ij} H^{\mathrm{in}}_{S,i},
 \qquad
 \widetilde{H}^{\mathrm{out}}_{S, j}
 =
 \sum_{i\in\mathcal{S}_r}
 w_{ij} H^{\mathrm{out}}_{S,i}.
 \label{eq:otla-weighted-activations}
 \end{equation}
 These weighted activations replace the single source layer activations normally used to estimate the input and output Procrustes maps in \cref{eq:procrustes}. We denote the resulting input and output maps as $R_{S\rightarrow j}^{\mathrm{in}}$ and $R_{S\rightarrow j}^{\mathrm{out}}$, respectively, where $S\rightarrow j$ indicates that multiple source layers can contribute to the alignment with  target layer $j$. The same weights $w_{ij}$ are applied to the source task vector blocks:
\begin{equation}
\widetilde{\tau}_{S, j}
=
\sum_{i\in\mathcal{S}_r}
w_{ij}\tau_{S,i}.
\label{eq:otla-weighted-task vector}
\end{equation}
The final transported update for target layer $j$ is then
\begin{equation}
\hat{\tau}_{T,j}
=
\left(R^{\mathrm{out}}_{S \to j}\right)^\top
\widetilde{\tau}_{S, j}
R^{\mathrm{in}}_{S \to j}.
\label{eq:otla-rebasin}
\end{equation}

Our formulation replaces the discrete choice of a single source layer required by existing re-basin methods with a weighted source representation, while leaving the subsequent Procrustes-based transport unchanged. Importantly, it operates directly on the activations and task vector blocks of the original source model, without requiring the duplication or materialization of additional blocks, as in the \emph{Block Extension} approach~\citep{rinaldi2026transporting}. The remaining problem is to determine the correspondence weights $w_{ij}$.

\subsection{Learning Layer Correspondences with Relaxed Optimal Transport}
\label{sec:learning-correspondences}

\begin{figure}
    \centering
    \includegraphics[width=0.95\linewidth]{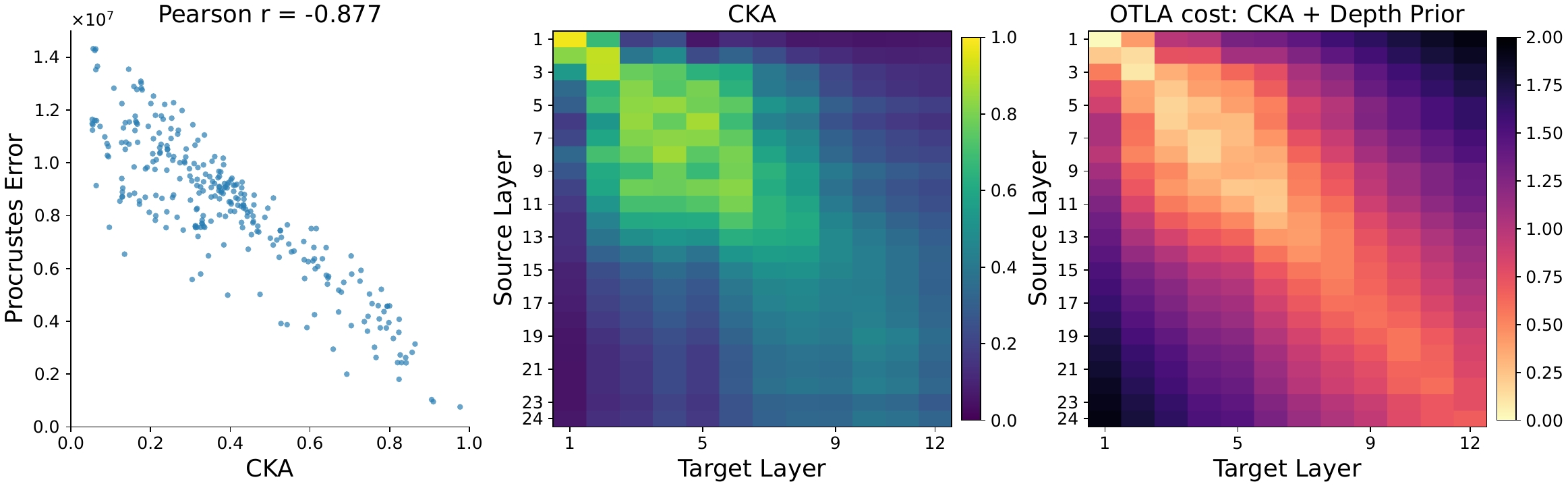}
    \caption{\textbf{Motivation for the OT cost.}
Left: For source-target query layer pairs on SVHN, CKA similarity is negatively correlated with Procrustes alignment error ($r=-0.877$), supporting its use for matching.
Center: For a given target (query) layer, several source layers can have similar CKA scores, leaving their correspondence ambiguous. Right: Adding relative depth distinguishes these candidates in the resulting cost matrix. Analysis on more datasets and layers is provided in~\cref{app:aa_procrustes_residual}.}
\label{fig:otla-plan}
\end{figure}
 We propose \textit{Optimal Transport Layer Alignment} (\otla{}) to estimate these weights. We favor source and target layers with similar representations and comparable relative depths. We combine these criteria into a cost matrix and solve a \textit{relaxed optimal transport} problem to jointly estimate $w_{ij}$.
 
\minisection{Transport Cost.} Given the calibration set $\mathcal{D}$ used for re-basin, 
we evaluate the frozen source and target  models and collect the output activations of every layer associated with computational role $r$. For $i\in\mathcal{S}_r$ and $j\in\mathcal{T}_r$, let $H^{\mathrm{out}}_{S,i}\in\mathbb{R}^{m\times d^{\mathrm{out}}_S}$ and $H^{\mathrm{out}}_{T,j}\in\mathbb{R}^{m\times d^{\mathrm{out}}_T}$ denote the activation matrices.

The correspondence weights determine which source representations are used to estimate the Procrustes maps (see \cref{eq:procrustes}). We therefore seek source layers whose representations admit low alignment error. Interestingly, across multiple datasets, we observe that higher Centered Kernel Alignment (CKA) similarity is generally associated with lower Procrustes alignment error (see \cref{fig:otla-plan}, left). We thus measure pairwise representational similarity using linear CKA:
\begin{equation}
s_{ij}
=
\cka\left(
H^{\mathrm{out}}_{S,i},
H^{\mathrm{out}}_{T,j}
\right),
\qquad
i\in\mathcal{S}_r,\quad
j\in\mathcal{T}_r.
\label{eq:layer-similarity}
\end{equation}
We use $s_{ij}$ to construct a transport cost matrix; the explicit CKA formula is provided in \cref{app:cka_theory}, and its computation for Theseus and BiCo is detailed in \cref{app:cka-computation}.

As transformer representations evolve across depth, source layers at different depths can have similar CKA scores for a target layer (\cref{fig:otla-plan}, center). We therefore complement CKA with a \textit{prior on relative depth} favoring pairs at comparable stages of their respective models. For $i\in\mathcal{S}_r$ and $j\in\mathcal{T}_r$, we define their normalized depths as:
\begin{equation}
p_i 
=
\frac{i-1}{|\mathcal{S}_r|-1},
\qquad
q_j
=
\frac{j-1}{|\mathcal{T}_r|-1}.
\label{eq:normalized-depth}
\end{equation}
Finally, we combine CKA similarity $s_{ij}$ and relative depth into the pairwise transport cost
\begin{equation}
C_{ij}
=
1-s_{ij}
+
\lvert p_i-q_j\rvert,
\label{eq:cost}
\end{equation}
where $1-s_{ij}$ measures representation dissimilarity and $\lvert p_i-q_j\rvert$ penalizes depth displacement. As shown in \cref{fig:otla-plan} (right), the depth term distinguishes layer pairs with similar CKA scores according to their relative positions.

\minisection{Relaxed Optimal Transport for Joint  Assignment.} The pairwise cost matrix $C\in\mathbb{R}^{|\mathcal{S}_r|\times|\mathcal{T}_r|}$ identifies compatible layer pairs. However, assigning each target \textit{independently} can repeatedly select the same source layers, whose updates are then transported to different target layers via Procrustes (\cref{eq:otla-rebasin}).  We therefore formulate layer matching as an \textit{optimal transport} (OT) problem~\citep{peyre2019ftml-computational}, identifying all source–target correspondences together and accounting for how each source layer is used across the target model.

Let $P\in\mathbb{R}_+^{|\mathcal{S}_r|\times|\mathcal{T}_r|}$ denote the transport plan, where $P_{ij}$ measures the assignment
between source layer $i$ and target layer $j$. OT minimizes the total matching cost $\langle P,C\rangle$, while fixing the plan row $P\mathbf{1}$ and column $P^\top\mathbf{1}$ sums to prescribed uniform marginals
(see \cref{app:balanced-optimal-transport} for details). If these marginals are fixed to be uniform, every source layer must contribute the same
total mass and every target layer must receive the same total mass, even when $C$ favors some layers over others.   

We instead treat source and target marginals
$a=\mathbf{1}/|\mathcal{S}_r|$ and
$b=\mathbf{1}/|\mathcal{T}_r|$
as soft constraints and propose to solve a \textit{relaxed} OT problem:
\begin{equation}
P^*=\arg\min_{P\geq0}
\langle P,C\rangle-\varepsilon H(P)
+
\varepsilon \left[\KLD(P\mathbf{1}\,\|\,a)
+\KLD(P^\top\mathbf{1}\,\|\,b)
\right],
\label{eq:relaxed-ot}
\end{equation}
where $H(P)=-\sum_{ij}P_{ij}(\log P_{ij}-1)$ is the entropy term, encouraging softer correspondences.
The KL terms penalize deviations from uniform source and target usage
without enforcing the marginals exactly. This allows the plan to
favor layer pairs with lower costs while discouraging excessive
concentration. We use the same coefficient $\varepsilon$ for entropy and the
marginal penalties to avoid an additional tuning parameter, and
solve it with log-domain Sinkhorn~\citep{chizat2018scaling}.

\minisection{From Transport Plan to Correspondence Weights.} For each target layer $j$, we convert the optimal transport plan $P^*$ into normalized correspondence weights:
\begin{equation} 
w_{ij} = \frac{P^*_{ij}} {\sum_{i'\in\mathcal{S}_r}P^*_{i'j}}, \qquad i\in\mathcal{S}_r, \label{eq:correspondence-weights} 
\end{equation} such that $\sum_{i\in\mathcal{S}_r}w_{ij}=1$. Since entropy regularization yields dense correspondences, we retain only the most relevant source layers. We sort the weights in descending order and select the smallest number of source layers whose cumulative weight accounts for at least a fraction $p\in(0,1]$: 
\begin{equation}
k_j = \min \left\{ k: \sum_{\ell=1}^{k} w_{(\ell),j} \geq p \right\},
\label{eq:cumulative-correspondence} 
\end{equation} where $w_{(1),j}\geq w_{(2),j}\geq\cdots$ denote the sorted correspondence weights for target layer $j$. We keep the $k_j$ source layers associated with the largest weights, set the remaining weights to zero, and renormalize the selected ones. This allows the number of matched source layers to adapt across target layers and computational roles, without imposing a one-to-one or many-to-one correspondence. See~\cref{app:pseudocode} for a detailed description of the OTLA Algorithm.

\section{Experimental Results}
We evaluate layer matching for task vector transport in vision and language across both depth and width mismatches, with a focus on the former. We study both model expansion and compression, compare OTLA against alternative layer-matching baselines, and ablate its individual components.

\subsection{Experimental Setup}
\label{sec:experimental-setup}

\minisection{Experimental Setting.}
For vision, following prior work~\citep{rinaldi2026transporting,son2026bico}, we report per-task and mean accuracy on eight classification tasks (Dataset details in \cref{app:impl_datasets}). We transport task vectors in both directions between OpenCLIP ViT-B/16 and ViT-L/14 pre-trained on DataComp-XL (12 and 24  blocks), and between ViT-B/16 and the 32-block ViT-H/14 models pre-trained on LAION-2B~\citep{cherti2023reproducible}. Cross-pretraining transfer from LAION-2B B/16 to DataComp-XL L/14 is reported in~\cref{app:different_pretrain}. For language, we evaluate Qwen2.5 0.5B $\leftrightarrow$ 1.5B using four IFEval metrics~\citep{zhou2023instruction}; benchmark details are in~\cref{app:impl_datasets}. These settings cover both \textit{expansion} and \textit{compression} across changes in model depth and width.

We integrate \otla{} into Theseus~\citep{rinaldi2026transporting} and BiCo~\citep{son2026bico}, changing only the layer-matching strategy while retaining their Procrustes-based transport procedures. We build on the \texttt{merge-and-rebase} codebase~\citep{panariello2026merge_and_rebase}, which provides implementations of both methods. By default, the calibration set $\mathcal{D}$ consists of $\mathcal{B}=10$ batches of 32 samples each.

Unless stated otherwise, $\alpha_t$ is validated per target task following Theseus~\citep{rinaldi2026transporting}. Strategies share calibration and validation data and coefficient searches (\cref{app:impl_validation}). We additionally evaluate a global fixed coefficient setting, where a single $\alpha$ is selected for each re-basin method, transfer direction, and matching strategy using CIFAR-100 validation data, and then held fixed across all eight downstream vision tasks without task-specific tuning.

We perform no target-model optimization after transport. Further dataset, model, and implementation details are in \cref{app:implementation}.

\minisection{Baselines.}
We compare \otla{} against several layer-matching baselines. \emph{Block Extension}~\citep{rinaldi2026transporting} materializes a source network matching the target depth by interpolating blocks before alignment. We additionally design three baselines operating directly on the original source architecture. \emph{Random} selects one source layer uniformly per target layer, \emph{Nearest Depth} selects the source layer minimizing $|p_i-q_j|$ (see Eq.~\ref{eq:normalized-depth}), and \emph{Kernel} combines nearby source layers using Gaussian weights over relative depth. Nearest Depth matches BiCo\textquotesingle s rule up to tie-breaking~\citep{son2026bico}. Since its original code is unavailable, we use \texttt{merge-and-rebase}\textquotesingle s BiCo implementation~\citep{panariello2026merge_and_rebase}, which uses Block Extension. Further details are provided in \cref{app:matching_strategy}.

\begin{table}[t]
\caption{
\textbf{Cross-architecture vision transport.}
Average test accuracy (\%) across eight tasks. The columns group model expansion (shallow-to-deep) and compression (deep-to-shallow).
Best results within each transport method are in \textbf{bold} and second-best \underline{underlined}. These results use $\mathcal{B}=10$.
}
\vspace{0.2em}
\label{tab:main-vision}
\centering
\small
\begin{tabular*}{\linewidth}{@{\extracolsep{\fill}}llcccc@{}}
\toprule
& &
\multicolumn{2}{c}{\textbf{Expansion}} &
\multicolumn{2}{c}{\textbf{Compression}} \\
\cmidrule(lr){3-4}
\cmidrule(lr){5-6}

\textbf{Transport} &
\textbf{Matching} &
$\mathrm{B}\!\rightarrow\!\mathrm{L}$ &
$\mathrm{B}\!\rightarrow\!\mathrm{H}$ &
$\mathrm{L}\!\rightarrow\!\mathrm{B}$ &
$\mathrm{H}\!\rightarrow\!\mathrm{B}$ \\
\midrule

\multicolumn{2}{l}{Target zero-shot}
    & 73.86 & 70.97 & 66.96 & 62.51 \\
\midrule

\multirow{5}{*}{\shortstack[c]{Theseus\\\citep{rinaldi2026transporting}}}
    & Block Extension \citep{rinaldi2026transporting}
        & 75.16 & 72.99 & -- & -- \\
    & Random
        & 76.01 & 72.98 & 67.84 & 65.01 \\
    & Kernel
        & 80.69 & \underline{76.52}
        & \underline{72.97} & \underline{66.77} \\
    & Nearest Depth
        & \underline{80.88} & 75.31
        & 72.41 & 65.96 \\
    & \textbf{\otla{}}
        & \textbf{82.78} & \textbf{79.12}
        & \textbf{74.88} & \textbf{68.54} \\
\midrule

\multirow{5}{*}{\shortstack[c]{BiCo\\\citep{son2026bico}}}
    & Block Extension~\citep{rinaldi2026transporting}
        & 78.00 & 76.68 & -- & -- \\
    & Random
        & 86.10 & 86.75 & 81.30 & 78.47 \\
    & Kernel
        & 87.09 & 87.33 & 80.72 & 79.31 \\
    & Nearest Depth
        & \underline{87.39} & \underline{87.47}
        & \underline{81.74} & \underline{80.42} \\
    & \textbf{\otla{}}
        & \textbf{88.59} & \textbf{88.35}
        & \textbf{83.84} & \textbf{82.98} \\
\bottomrule
\end{tabular*}
\end{table}

\subsection{Comparison with Block Extension and Other Assignment Strategies}

\begin{figure}
    \centering
    \includegraphics[width=0.95\linewidth]{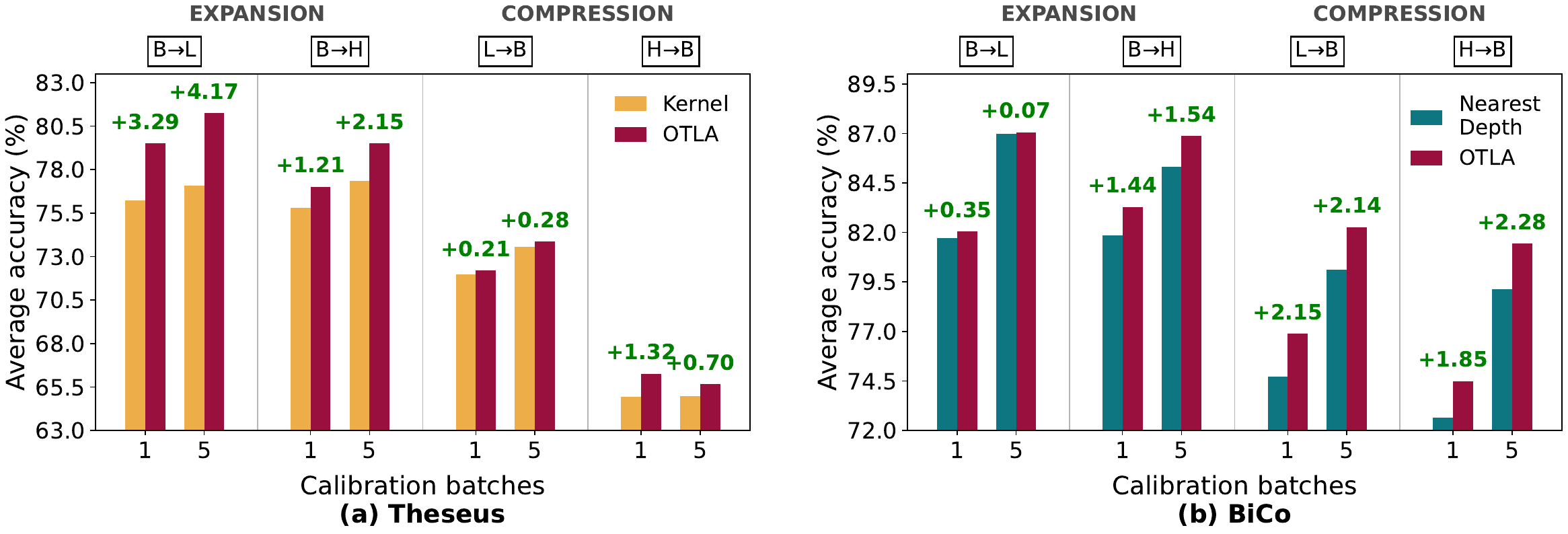}
    \caption{\textbf{Scalability across model sizes and transport directions.} Average accuracy on eight vision tasks for re-basin between ViT-B/16 (B), ViT-L/14 (L), and ViT-H/14 (H), using $\mathcal{B}\in\{1,5\}$ calibration batches. We compare OTLA with the strongest layer-matching baseline for \textbf{(a)} Theseus (Kernel) and \textbf{(b)} BiCo (Nearest Depth), on both model expansion (B$\rightarrow$L, B$\rightarrow$H) and compression (L$\rightarrow$B, H$\rightarrow$B). Numbers above each pair report OTLA accuracy relative to the baseline.
    }
    \label{fig:scalabiltiy}
\end{figure}

\minisection{Assignment Strategies vs Block Extension.} In \cref{tab:main-vision}, we compare layer-matching strategies for \emph{model expansion} from ViT-B/16 to ViT-L/14 (B$\rightarrow$L) and ViT-H/14 (B$\rightarrow$H), and \emph{model compression}, from ViT-L/14 to ViT-B/16 (L$\rightarrow$B) and from ViT-H/14 to ViT-B/16 (H$\rightarrow$B), reporting average test accuracy over eight tasks. \textit{Block Extension}~\citep{rinaldi2026transporting} supports network expansion by design, but not compression. Overall, direct layer assignment is more effective than extending the source architecture: \textit{Random Assignment} matches Block Extension in Theseus and improves over it by more than $9$ points in BiCo. Adding structure in the assignment strategy helps: the many-to-one Gaussian Kernel assignment substantially improves over the Random one in Theseus, but yields marginal gains in BiCo, where Nearest Depth is the strongest baseline.
Across all architecture pairs and both re-basin methods, \otla{}  performs best by learning adaptive weighted correspondences. Compared with Block Extension, it improves Theseus by $7.62$ points on $B\rightarrow L$ and $6.13$ on $B \rightarrow H$, and BiCo by $11.13$ points on average across the two expansion settings. Compared to Nearest Depth, \otla{} improves by $1.95$ points on average in expansion and $2.43$ points in compression. Per-task results for all architecture pairs are reported in \cref{app:calibration-budget}.

\minisection{OTLA scalability.} We vary the number of calibration batches $\mathcal{B} \in \{1, 5\}$ to assess OTLA with limited calibration data. \Cref{fig:scalabiltiy} compares it with the nearest competitors: Kernel in Theseus and Nearest Depth in BiCo; per task results are reported in \cref{app:calibration-budget}. For Theseus, \otla{} consistently improves over Kernel, with the largest gains in expansion. Improvements are smaller under compression, particularly for L$\rightarrow$B. With BiCo, \otla{} also outperforms Nearest Depth for all directions and calibration budgets, with the largest gains on B$\rightarrow$H and the two compression settings.

\begin{wraptable}[12]{r}{0.40\textwidth}
\centering
\vspace{-\intextsep}
\vspace{-0.15in}
\caption{\textbf{Globally fixed $\alpha$.} Mean accuracy (\%) on eight tasks; $\alpha$ is selected on CIFAR-100 and fixed across tasks. Target zero-shot: 73.86\% (B$\to$L), 66.96\% (L$\to$B). \textbf{Bold}/\underline{underline}: best/second.}
\vspace{0.2em}
\label{tab:fixed-alpha}
\scriptsize
\setlength{\tabcolsep}{2pt}
\begin{tabular*}{\linewidth}{@{\extracolsep{\fill}}lrrrr@{}}
\toprule
 & \multicolumn{2}{c}{\textbf{Theseus}} & \multicolumn{2}{c}{\textbf{BiCo}} \\
\cmidrule(lr){2-3}\cmidrule(lr){4-5}
\textbf{Matching} & B$\to$L & L$\to$B & B$\to$L & L$\to$B \\
\midrule
Block Extension & 74.59 & -- & 78.23 & -- \\
Random & 73.99 & 67.41 & 83.66 & 76.14 \\
Kernel & \underline{78.36} & 68.05 & 85.72 & 79.88 \\
Nearest Depth & 77.59 & \underline{68.06} & \underline{87.22} & \underline{81.07} \\
\textbf{\otla} & \textbf{79.97} & \textbf{71.28} & \textbf{88.58} & \textbf{82.76} \\
\bottomrule
\end{tabular*}
\end{wraptable}

\minisection{Globally Fixed Coefficient.} OTLA leads in all four settings (\cref{tab:fixed-alpha}). Switching from per-task tuning of $\alpha_t$ (\cref{tab:main-vision}) to a globally fixed $\alpha$  reduces the accuracy of OTLA with Theseus by 2.81 points in expansion and 3.60 in compression. For OTLA with BiCo, the corresponding drops are  0.01 and 1.08 points. Thus, OTLA remains effective without downstream coefficient tuning.

\minisection{Language Models.} OTLA leads across all metrics in all four settings (\cref{tab:qwen-ifeval}). Compared to the best baseline per metric, OTLA with Theseus improves accuracy by an average of 1.86 points in expansion and 3.91 in compression. For OTLA with BiCo, the corresponding gains are 1.59 and 2.99 points. Thus, OTLA remains effective on language models. Definitions of instruction-level strict (IS) and loose (IL) accuracy and prompt-level strict (PS) and loose (PL) accuracy are provided in~\cref{app:impl_datasets}.

\begin{table}[!t]
\caption{\textbf{Language transfer.} Qwen2.5 0.5B $\to$ 1.5B and reverse IFEval accuracy (\%). IS/IL, PS/PL: instruction and prompt strict/loose (scores). \textbf{Bold}/\underline{underline}: best/second.}
\vspace{0.2em}
\label{tab:qwen-ifeval}
\centering
\scriptsize
\setlength{\tabcolsep}{2.5pt}
\begin{tabular*}{\linewidth}{@{\extracolsep{\fill}}ll*{8}{r}@{}}
\toprule
 & & \multicolumn{4}{c}{\textbf{Expansion}} & \multicolumn{4}{c}{\textbf{Compression}} \\
\cmidrule(lr){3-6}\cmidrule(lr){7-10}
\textbf{Method} & \textbf{Matching} & IS & IL & PS & PL & IS & IL & PS & PL \\
\midrule
\multicolumn{2}{l}{Target zero-shot} & 29.63 & 31.02 & 21.28 & 23.40 & 24.07 & 25.00 & 14.89 & 15.60 \\
\midrule
\multirow{5}{*}{Theseus} & Block Extension & 32.41 & 32.87 & \underline{25.53} & \underline{26.24} & -- & -- & -- & -- \\
 & Random & 33.80 & 34.26 & \underline{25.53} & \underline{26.24} & \underline{27.78} & 28.70 & \underline{20.57} & \underline{21.99} \\
 & Kernel & \underline{34.26} & \underline{35.19} & 24.82 & \underline{26.24} & 26.39 & 29.17 & 18.44 & 21.28 \\
 & Nearest Depth & 32.41 & 32.87 & 24.82 & 25.53 & 27.31 & \underline{30.09} & 17.02 & 19.15 \\
 & \textbf{\otla} & \textbf{37.50} & \textbf{37.96} & \textbf{26.24} & \textbf{26.95} & \textbf{32.87} & \textbf{34.26} & \textbf{23.40} & \textbf{25.53} \\
\midrule
\multirow{5}{*}{BiCo} & Block Extension & 37.04 & 38.89 & 25.53 & 28.37 & -- & -- & -- & -- \\
 & Random & 33.80 & 34.72 & 24.11 & 25.53 & 25.00 & 26.85 & 17.02 & 19.15 \\
 & Kernel & 37.96 & 40.74 & 27.66 & 31.21 & 27.31 & 28.70 & 18.44 & 20.57 \\
 & Nearest Depth & \underline{39.35} & \underline{41.20} & \underline{29.08} & \underline{31.91} & \underline{29.17} & \underline{31.48} & \underline{19.15} & \underline{21.28} \\
 & \textbf{\otla} & \textbf{40.28} & \textbf{41.67} & \textbf{31.91} & \textbf{34.04} & \textbf{31.02} & \textbf{35.19} & \textbf{21.28} & \textbf{25.53} \\
\bottomrule
\end{tabular*}
\end{table}

\subsection{Ablations}
\label{sec:ablations}
In this section we ablate the components of \otla{} using Theseus with $\mathcal{B}=10$ calibration batches. Additional ablations and detailed analyses are reported in \cref{app:ablations}.

\minisection{CKA and Relative Depth.} \Cref{tab:otla_cka_vs_depth_ablation} ablates the two terms of the transport cost in \cref{eq:cost}. Using both yields the highest average accuracy in expansion and compression, with the highest improvement in compression. Among the single-term variants, CKA performs better in expansion, while the relative-depth prior performs better in compression. This suggests that the two signals are complementary, with their relative importance depending on the transfer direction.

\begin{table*}[t]
\caption{\textbf{CKA and relative depth ablation.} Theseus accuracy (\%) for ViT-B/16 $\leftrightarrow$ ViT-L/14 ($\mathcal{B}=10$). Best values are in bold, and second-best underlined in each direction and column.}
\vspace{0.2em}
\label{tab:otla_cka_vs_depth_ablation}
\centering
\resizebox{\linewidth}{!}{%
\begin{tabular}{ccc *{9}{c}}
\toprule
\textbf{Direction} & \textbf{CKA} & \textbf{Prior}
& \textbf{EUROSAT} & \textbf{SVHN} & \textbf{GTSRB}
& \textbf{RESISC45} & \textbf{DTD} & \textbf{CARS}
& \textbf{MNIST} & \textbf{SUN397} & \textbf{AVG} \\
\midrule
\multirow{3}{*}{B$\rightarrow$L}
& \redxmark & \greencmark
& \underline{85.97} & 83.47 & \textbf{77.94} & \textbf{76.44}
& 66.67 & \underline{92.99} & \underline{96.67} & 73.76 & 81.74 \\
& \greencmark & \redxmark
& 84.57 & \textbf{85.51} & 75.38 & 75.40
& \underline{69.86} & \textbf{93.17} & \textbf{97.74}
& \textbf{74.32} & \underline{81.99} \\
& \ourcell{\greencmark} & \ourcell{\greencmark}
& \ourcell{\textbf{89.14}} & \ourcell{\underline{85.08}} & \ourcell{\underline{77.25}}
& \ourcell{\underline{76.07}} & \ourcell{\textbf{71.63}} & \ourcell{\underline{92.99}}
& \ourcell{96.07} & \ourcell{\underline{73.98}} & \ourcell{\textbf{82.78}} \\
\midrule
\multirow{3}{*}{L$\rightarrow$B}
& \redxmark & \greencmark
& \underline{68.93} & 76.11 & \textbf{63.65}
& \underline{70.42} & \textbf{62.29} & \underline{89.01}
& \underline{89.54} & \underline{70.14} & \underline{73.76} \\
& \greencmark & \redxmark
& 64.36 & \underline{77.01} & 62.73 & 70.21
& 58.69 & \textbf{89.06} & \textbf{91.20} & 70.13 & 72.92 \\
& \ourcell{\greencmark} & \ourcell{\greencmark}
& \ourcell{\textbf{76.83}} & \ourcell{\textbf{79.65}} & \ourcell{\underline{62.93}}
& \ourcell{\textbf{71.92}} & \ourcell{\underline{60.34}} & \ourcell{88.99}
& \ourcell{87.97} & \ourcell{\textbf{70.41}} & \ourcell{\textbf{74.88}} \\
\bottomrule
\end{tabular}}
\end{table*}

\minisection{Independent Assignment versus Optimal Transport.}
\Cref{tab:otla_cost_ablation} compares OTLA with an independent assignment that replaces optimal transport with a column-wise normalization of the same cost matrix (\cref{eq:cost}), retaining the cumulative threshold $p$. In expansion (B$\rightarrow$L), OTLA improves on every task, with the largest gains on EuroSAT, SVHN, and GTSRB. These consistent gains support jointly optimizing layer correspondences via optimal transport rather than assigning each target independently. Similar results for compression (L$\rightarrow$B) are reported in~\cref{app:aa_cost_vs_ot}.

\begin{table*}[t]
\caption{\textbf{Independent assignment versus Optimal Transport.} Theseus accuracy (\%) on ViT-B/16 $\rightarrow$ ViT-L/14 ($\mathcal{B}=10$). Both use the same matching cost; only OTLA jointly optimizes assignments.}
\vspace{0.2em}
\label{tab:otla_cost_ablation}
\centering
\resizebox{\linewidth}{!}{%
    \begin{tabular}{c *{9}{c}}
        \toprule
        \textbf{Setting} & \textbf{EUROSAT} & \textbf{SVHN} & \textbf{GTSRB} & \textbf{RESISC45} & \textbf{DTD} & \textbf{CARS} & \textbf{MNIST} & \textbf{SUN397} & \textbf{AVG} \\
        \midrule
        Cost Only & 73.50 & 74.56 & 63.92 & 72.93 & 66.37 & 92.98 & 93.38 & 73.56 & 76.40 \\
        \ourrow
        OTLA & \textbf{89.14} & \textbf{85.08} & \textbf{77.25} & \textbf{76.07} & \textbf{71.63} & \textbf{92.99} & \textbf{96.07} & \textbf{73.98} & \textbf{82.78} \\
        \bottomrule
    \end{tabular}}
\end{table*}

\minisection{Marginal Constraints.} \Cref{tab:otla_kl_ablation} compares standard OT, which fixes both marginals, with our formulation, which penalizes deviations from uniform source and target usage through KL terms. Relaxation improves average accuracy by 1.59 points in expansion and 0.39 points in compression. The compression results are more task-dependent: gains on SVHN and EuroSAT are partly offset by drops on MNIST and GTSRB. Overall, relaxing the marginals is most beneficial for expansion.

\begin{table*}[t]
\caption{\textbf{Optimal Transport Formulation Ablation.} Theseus test accuracy (\%) for ViT-B/16 $\leftrightarrow$ ViT-L/14 with $\mathcal{B}=10$. Average gains are relative to balanced OT in the same direction.}
\vspace{0.2em}
\label{tab:otla_kl_ablation}
\centering
\resizebox{\linewidth}{!}{%
\begin{tabular}{cc *{9}{c}}
\toprule
\textbf{Direction} & \textbf{OT Formulation}
& \textbf{EUROSAT} & \textbf{SVHN} & \textbf{GTSRB}
& \textbf{RESISC45} & \textbf{DTD} & \textbf{CARS}
& \textbf{MNIST} & \textbf{SUN397} & \textbf{AVG} \\
\midrule
\multirow{2}{*}{B$\rightarrow$L}
& Standard
& 84.12 & 82.81 & 76.30 & \textbf{76.19} & 66.61 & \textbf{92.99} & \textbf{96.53} & 73.94 & 81.19  \\
& \ourcell{Relaxed}
& \ourcell{\textbf{89.14}} & \ourcell{\textbf{85.08}} & \ourcell{\textbf{77.25}} & \ourcell{76.07} & \ourcell{\textbf{71.63}} & \ourcell{\textbf{92.99}} & \ourcell{96.07} & \ourcell{\textbf{73.98}}
& \ourcell{\textbf{82.78}} \\
\midrule
\multirow{2}{*}{L$\rightarrow$B}
& Standard
& 74.03 & 74.76 & \textbf{65.88} & 70.97 & 57.92 & 88.88 & \textbf{93.37} & 70.13 & 74.49  \\
& \ourcell{Relaxed}
& \ourcell{\textbf{76.83}} & \ourcell{\textbf{79.65}} & \ourcell{62.93} & \ourcell{\textbf{71.92}} & \ourcell{\textbf{60.34}} & \ourcell{\textbf{88.99}} & \ourcell{87.97} & \ourcell{\textbf{70.41}}
& \ourcell{\textbf{74.88}} \\
\bottomrule
\end{tabular}}
\end{table*}

\subsection{Analysis of the Optimal Transport Plan}
\begin{figure}[!htbp]
    \centering
    \includegraphics[width=\linewidth]{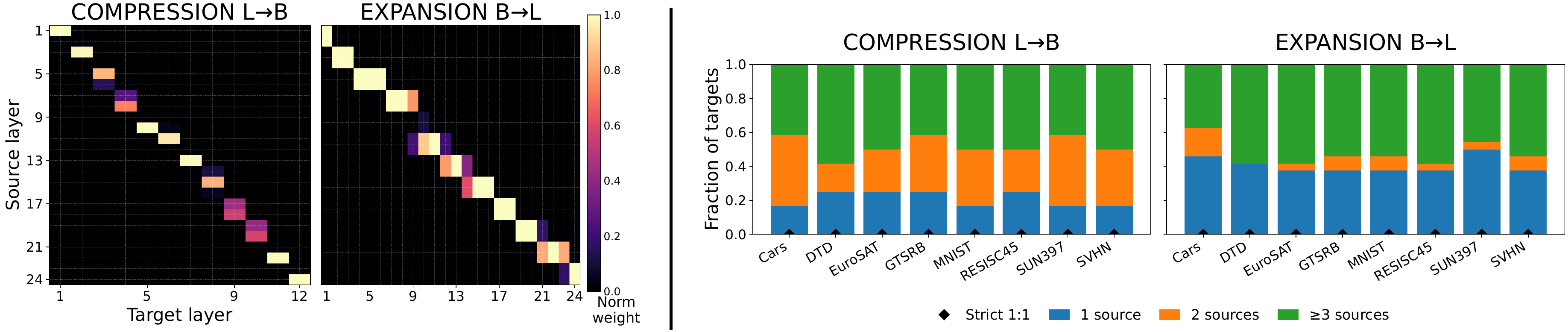}
    \caption{\textbf{Transport structure and matching cardinality under expansion and compression.} Left: normalized transport plan (see Eq.~\ref{eq:correspondence-weights}) for SVHN query projections before cumulative selection, for ViT-L/14 $\rightarrow$ ViT-B/16 and ViT-B/16 $\rightarrow$ ViT-L/14. Expansion often reuses a source layer across consecutive targets, while compression combines multiple source layers for the same target. Right: fractions of target query layers selecting one, two, or at least three source layers after cumulative selection ($p=0.99$) across eight tasks. Black diamonds indicate strict one-to-one matches}
    \label{fig:otla_transport_and_cardinality}
\end{figure}

We analyze the correspondences learned by \otla{} for ViT-B/16 $\leftrightarrow$ ViT-L/14 in \cref{fig:otla_transport_and_cardinality}. The left heatmaps show the normalized correspondence weights obtained by solving the optimal plan in \cref{eq:relaxed-ot,eq:correspondence-weights} for SVHN query projections; brighter cells indicate larger weights. Unlike nearest-depth matching, which assigns a single source layer to each target, \otla{} learns structured many-to-one and one-to-many correspondences. \textit{During compression} ($L\rightarrow B$), weights often extend vertically, indicating that a target combines multiple source layers. \textit{During expansion} ($B\rightarrow L$), horizontal runs show that the same source layer is reused across consecutive targets.

The right panels quantify the number of sources selected per target across all eight datasets. Most targets select multiple sources in both directions, with matches involving at least three sources remaining common. Compression generally exhibits fewer single-source and more two-source matches than expansion. These results show that \otla{} adapts the matching cardinality to each target rather than enforcing a fixed one-to-one assignment. Additional visualizations are provided in \cref{app:aa_ot_plan}.

\section{Conclusions}
In this paper, we introduced a weighted formulation for task vector re-basin that replaces fixed layer assignments with adaptive source-target correspondences. The same weights combine source representations for alignment and layer-wise task vectors for transport, supporting both model expansion and compression. We proposed \otla{}, a training-free method that learns correspondences through relaxed optimal transport using representational similarity and relative depth. When integrated into recent re-basin methods, OTLA consistently outperforms fixed assignments and Block Extension, across vision and language models in both expansion and compression. These gains also hold across models with a different pre-train (Appendix~\ref{app:different_pretrain}) and when using a globally fixed coefficient. Our results highlight layer correspondence as a key component of task vector re-basin.

\minisection{Limitations and Future Work.}
\otla{} assumes that source and target representations can be aligned via a  Procrustes transformation, as required by the underlying re-basin methods (see~\cref{app:compatibility}). Moreover, it introduces a slight computational overhead compared with heuristic matching (see~\cref{app:aa_resources}). Since \otla{} is independent of the alignment strategy, future work could combine it with alternatives to Procrustes for model re-basin.

 
\section*{Acknowledgements}
The work was partially funded by Villanova, a project financed by IPCEI CIS, Prog. n. SA. 102519 - CUP B29J24000850005. We acknowledge the CINECA award under the ISCRA initiative, for the availability of high performance computing resources and support. The authors gratefully acknowledge Anthropic for providing access to Claude through the Claude Team plan for scientists.

\section*{AI Use Statement}
We used generative AI tools solely for limited language editing, including stylistic refinement and grammar correction. We did not use these tools for literature retrieval or discovery, research ideation or execution, drafting sections of the paper, generating synthetic data, or deriving mathematical claims. All AI-assisted edits were reviewed by the authors, who take full responsibility for the paper's final content, claims, and artifacts.

\section*{Reproducibility Statement}
We have taken steps to ensure the reproducibility of our work. The full source code and scripts to reproduce the results are publicly available. All experiments were performed on publicly available datasets, and details of model architectures, and main training hyperparameters are given in the main paper with additional details included in the Appendix.


\bibliography{iclr2027_conference}
\bibliographystyle{iclr2027_conference}

\newpage
\appendix
\clearpage
\begin{appendices}
\crefalias{section}{appendix}
\crefalias{subsection}{appendix}
\crefalias{subsubsection}{appendix}

\section*{Appendix}

The appendices are organized as follows:
\begin{itemize}
    \item (\ref{app:pseudocode}) The OTLA Algorithm
    \item (\ref{app:cka_theory}) Linear Centered Kernel Alignment
    \item (\ref{app:balanced-optimal-transport}) Optimal Transport
    \item (\ref{app:matching_strategy}) Evaluated Depth Matching Strategies
    \item (\ref{app:compatibility}) Compatibility Assumption
    \item (\ref{app:implementation}) Implementation and Evaluation Details
        \subitem (\ref{app:cka-computation}) CKA Computation for OTLA with Theseus and BiCo
        \subitem (\ref{app:impl_calibration}) Calibration and Matching
        \subitem (\ref{app:impl_hyperparams}) Implementation Details
        \subitem (\ref{app:impl_validation}) Validation-based Update Scaling
        \subitem (\ref{app:impl_datasets}) Dataset Details
    \item (\ref{app:different_pretrain}) Experiments across different pre-training datasets
    \item (\ref{app:ablations}) Additional Ablations \& Analyses
        \subitem (\ref{app:aa_sensitivity}) Sensitivity Analysis to Regularization and Cumulative Selection
        \subitem (\ref{app:aa_role_correspondences}) Role-specific Correspondences
        \subitem (\ref{app:aa_cost_vs_ot}) Independent Assignment versus Optimal Transport
        \subitem (\ref{app:aa_kernel_ablation}) Local Kernel Alternatives
        \subitem (\ref{app:aa_ot_plan}) Extended Analysis of the Optimal Transport Plan
        \subitem (\ref{app:aa_procrustes_residual}) CKA and Procrustes Residuals across Computational Roles
        \subitem (\ref{app:aa_matching_error}) Procrustes Residual and Downstream Accuracy across Matching Strategies
        \subitem (\ref{app:aa_marginal_stability}) Stability of Relaxed OT Across Calibration Sets
        \subitem (\ref{app:aa_aggregation_order}) Aggregate then Align versus Align then Aggregate
        \subitem (\ref{app:aa_resources}) Wall Time and Peak Memory Usage
    \item (\ref{app:calibration-budget}) Calibration Budget Analysis
        \subitem (\ref{app:cb_expansion}) Expansion
        \subitem (\ref{app:cb_compression}) Compression
\end{itemize}

\newpage

\section{The OTLA Algorithm}
\label{app:pseudocode}

The OTLA Algorithm groups source and target layers by computational role and collects their activations from a calibration set. It then constructs a pairwise cost matrix between source and target models in \cref{eq:cost} by combining CKA similarity with relative depth, and solves the relaxed optimal transport problem in \cref{eq:relaxed-ot}. The resulting transport plan is converted into correspondence weights through \cref{eq:correspondence-weights}, from which the most relevant source layers are selected according to the cumulative criterion in \cref{eq:cumulative-correspondence}. The resulting weights are used to build the weighted activations and task vector blocks in Eqs.~\ref{eq:otla-weighted-activations} and \ref{eq:otla-weighted-task vector}, which are then used by any Procrustes-based re-basin procedure (\eg Theseus or BiCo, see Eq.~\ref{eq:otla-rebasin}). See \cref{alg:otla} for pseudocode.

\begin{algorithm}[H]
\caption{Optimal Transport Layer Alignment (OTLA)}
\label{alg:otla}
\begin{algorithmic}[1]
\REQUIRE Source task vector $\tau_S$, source fine-tuned model $\theta_S^{ft}$,
target zero-shot model $\theta_T^0$, calibration set $\mathcal{D}$, role-specific layer index sets $\{(\mathcal{S}_r,\mathcal{T}_r)\}_r$,
regularization $\varepsilon>0$, threshold $p\in(0,1]$
\ENSURE Transported target task vector $\hat{\tau}_T$
\FOR{each computational role $r$}
  \STATE Collect centered input activations 
  $H^{\mathrm{in}}_{S,i}$ and $H^{\mathrm{in}}_{T,j}$ 
  from $\theta_{S,i}^{ft}$ and $\theta_{T,j}^0$, on $\mathcal{D}$ for $i\in\mathcal{S}_r$, $j\in\mathcal{T}_r$
  \STATE Collect centered output representations
  $H^{\mathrm{out}}_{S,i}$ and $H^{\mathrm{out}}_{T,j}$ from $\theta_{S,i}^{ft}$ and $\theta_{T,j}^0$,
  using activations (\textsc{Theseus}) or gradients (\textsc{BiCo}) on $\mathcal{D}$ for $i\in\mathcal{S}_r$, $j\in\mathcal{T}_r$ 
  \STATE Compute the cost matrix $C$ from output CKA and relative depth
  \algcomment{\cref{eq:cost}}
  \STATE Solve relaxed OT with regularization $\varepsilon$ to obtain $P^*$ 
  \algcomment{\cref{eq:relaxed-ot}}
  \FOR{each target layer $j\in\mathcal{T}_r$}
    \STATE Normalize the transport column
    $w_{ij}\leftarrow
    \frac{P^*_{ij}}{\sum_{i'\in\mathcal{S}_r}P^*_{i'j}}$
    \algcomment{\cref{eq:correspondence-weights}}
    \STATE Retain the top-$p$ weights and renormalize
    \algcomment{\cref{eq:cumulative-correspondence}}
    \STATE $\widetilde H^{\mathrm{in}}_{S,j}\leftarrow
    \sum_{i\in\mathcal{S}_r}w_{ij}H^{\mathrm{in}}_{S,i}$ \quad     $\widetilde H^{\mathrm{out}}_{S,j}\leftarrow
    \sum_{i\in\mathcal{S}_r}w_{ij}H^{\mathrm{out}}_{S,i}$
    \algcomment{\cref{eq:otla-weighted-activations}}
    \STATE $\widetilde\tau_{S,j}\leftarrow
    \sum_{i\in\mathcal{S}_r}w_{ij}\tau_{S,i}$
    \algcomment{\cref{eq:otla-weighted-task vector}}
    \STATE $R^{\mathrm{in}}_{S\rightarrow j}\leftarrow
    \operatorname{Procrustes}(
    \widetilde H^{\mathrm{in}}_{S,j},H^{\mathrm{in}}_{T,j})$
    \quad $R^{\mathrm{out}}_{S\rightarrow j}\leftarrow
    \operatorname{Procrustes}(
    \widetilde H^{\mathrm{out}}_{S,j},H^{\mathrm{out}}_{T,j})$
    \algcomment{\cref{eq:procrustes}}
    \STATE $\hat\tau_{T,j}\leftarrow
    (R^{\mathrm{out}}_{S\rightarrow j})^\top
    \widetilde\tau_{S,j}R^{\mathrm{in}}_{S\rightarrow j}$
    \algcomment{\cref{eq:otla-rebasin}}
  \ENDFOR
\ENDFOR
\end{algorithmic}
\end{algorithm}

\section{Linear Centered Kernel Alignment}
\label{app:cka_theory}
 
For two row-aligned activation matrices $U$ and $V$, let $\bar U$ and $\bar V$ denote their column-centered versions. Linear Centered Kernel Alignment (CKA)~\citep{kornblith2019similarity} is defined as:
\begin{equation}
  \cka(U,V)
  =\frac{\lVert \bar U^{\top}\bar V\rVert_F^2}
  {\lVert \bar U^{\top}\bar U\rVert_F\,
   \lVert \bar V^{\top}\bar V\rVert_F},
  \label{eq:linear-cka}
\end{equation}
and measures representational similarity even when $U$ and $V$ have different feature dimensions.

\section{Optimal Transport}
\label{app:balanced-optimal-transport}
Given a pairwise cost matrix $C\in\mathbb{R}^{|\mathcal{S}_r|\times|\mathcal{T}_r|}$, let
$P\in\mathbb{R}_{+}^{|\mathcal{S}_r|\times|\mathcal{T}_r|}$
denote a transport plan, where $P_{ij}$ represents the assignment mass between source layer $i$ and target layer $j$. Let $a=\frac{\mathbf{1}}{|\mathcal{S}_r|}$  and  $b=\frac{\mathbf{1}}{|\mathcal{T}_r|}$ denote uniform source and target marginals. Entropy-regularized  optimal transport is defined as
\begin{equation}
P^*=\arg\min_{P\geq0}
\langle P,C\rangle-\varepsilon H(P)
\quad
\text{s.t.}
\quad
P\mathbf{1}=a,
\qquad
P^\top\mathbf{1}=b,
\label{eq}
\end{equation}
where $H(P)=-\sum_{ij}P_{ij}(\log P_{ij}-1)$ is the entropy term and $\varepsilon>0$ controls the softness of the transport plan. The marginal constraints prescribe how much total assignment weight each source layer can distribute and each target layer must receive. In the relaxed formulation presented in the main paper (see \cref{eq:relaxed-ot}), these equalities are replaced by KL penalties, allowing the total assignment weights to deviate from the prescribed marginals $a$ and $b$ when favored by the transport cost.

\section{Evaluated Depth Matching Strategies}
\label{app:matching_strategy}

We compare layer matching strategies within Theseus~\citep{rinaldi2026transporting} and BiCo~\citep{son2026bico}, separating the choice of layer correspondence from the downstream transport method. Except for materialized Block Extension, the baseline inherited from prior work, the remaining strategies provide controlled comparisons that use the correspondence weights $\{w_{ij}\}_{i\in\mathcal{S}_r}$, for each target layer $j$, where $\mathcal{S}_r$ contains the source layers with a compatible role.

\textbf{Block Extension.}
This baseline explicitly expands the source architecture to the target depth before applying re-basin. Alignment is therefore estimated using the expanded source network. It supports only expansion and does not natively handle compression.

\textbf{Nearest-depth matching.}
Each target layer $j$ is assigned to the source layer with the closest normalized depth:
\begin{equation}
    i^*(j)
    =
    \arg\min_{i\in\mathcal{S}_r} \left|p_i-q_j\right|,
    \qquad
    w_{ij}
    =
    \mathbb{I}\!\left[i=i^*(j)\right].
\end{equation}

This is the layer-matching rule used in the original BiCo method~\citep{son2026bico}, up to tie-breaking conventions.

\textbf{Random Matching}: For each target layer $j$, independently sample a source layer uniformly from the compatible set, with replacement:
\begin{equation}
I_j  \sim 
\operatorname{Uniform}(\mathcal{S}_r),
\qquad
w_{ij}=\mathbb{I}[i=I_j].
\end{equation}
Thus, a source layer may be assigned to multiple targets.

\textbf{Kernel}: This depth-based soft matching assigns weights $w_{ij}$ using a Gaussian kernel of size 6 and unit standard deviation, centered at the relative depth $q_j$ of target layer $j$. Weights are restricted to a local source-layer neighborhood and normalized to sum to one. Comparisons between Uniform and Gaussian kernel with different kernel sizes are reported in \cref{app:aa_kernel_ablation}.

\section{Compatibility Assumption}
\label{app:compatibility}
When integrated into Theseus and BiCo~\citep{rinaldi2026transporting,son2026bico}, \otla{} inherits the assumption that source and target representations can be approximately aligned via an orthogonal Procrustes transformation~(\cref{eq:procrustes}). Our weighted formulation additionally assumes that source layers sharing the same computational role have sufficiently compatible representations and task vectors for weighted aggregation (\cref{eq:otla-weighted-activations,eq:otla-weighted-task vector}). We empirically assess these assumptions through an analysis of the aggregation order~(\cref{app:aa_aggregation_order}) and a comparison of Procrustes residuals~(\cref{app:aa_matching_error}).

\section{Implementation and Evaluation Details}
\label{app:implementation}

\subsection{CKA Computation for OTLA with Theseus and BiCo}
\label{app:cka-computation}
For integrating OTLA into Theseus, we compute linear CKA between the output activations $H^{\mathrm{out}}_{S,i}$ and $H^{\mathrm{out}}_{T,j}$, as in \cref{eq:layer-similarity}. For BiCo, we instead compute CKA on the corresponding output gradients, following the gradient-based signal used by BiCo. Apart from the signal used to compute $s_{ij}$, the rest of the OTLA pipeline remains unchanged.

\subsection{Calibration and Matching}
\label{app:impl_calibration}
The main comparisons use $\mathcal{B}=10$ batches of 32 training examples, sampled uniformly at random to construct the calibration set, following the protocol of Theseus~\citep{rinaldi2026transporting}. OTLA uses the same calibration set required for Procrustes by both Theseus and BiCo~\citep{son2026bico}. Source task vectors are computed from the fine-tuned checkpoints used by the Theseus evaluation pipeline. The source and target networks retain their original depth for all matching strategies except for Block Extension. For different patch sizes, we use Theseus spatial bilinear interpolation to align patch-token grids before flattening the sample and token axes. A shared reservoir sample preserves row correspondence across the source and target layers. Without sampling, the four directions (B$\to$L, L$\to$B, B$\to$H, H$\to$B) yield 82,240, 63,040, 82,240, and 63,040 rows, respectively. A row is one token’s activation for one image at one layer. For CKA, the reservoir retains at most 40,960 rows in either B/16$\leftrightarrow$L/14 direction and 16,384 rows in either B/16$\leftrightarrow$H/14 direction to limit system memory use.

\subsection{Implementation Details}
\label{app:impl_hyperparams}

We solve the relaxed problem in double precision with log-domain Sinkhorn updates. It checks convergence every ten iterations, using tolerance $10^{-4}$, with a cap of 10,000 iterations. We fix $(\varepsilon,p)=(0.005,0.99)$ in every vision setting. 

\subsection{Validation-based Update Scaling}
\label{app:impl_validation}
Following the protocol of Theseus~\citep{rinaldi2026transporting} and BiCo~\citep{son2026bico}, for each vision and language task and matching strategy, $\alpha_t$ is selected by validation accuracy along a grid with step 0.1, starting at zero. All the configurations cap this grid at 20, with early-stopping patience parameters of 10. Test data are used only to evaluate the selected update.

All compared matching strategies receive the same labeled validation set and tuning opportunity of $\alpha_t$. Calibration examples are shared across strategies and used for matching and alignment. In the fixed-coefficient control, with a global $\alpha$ in \cref{tab:fixed-alpha}, we instead construct a CIFAR-100 task vector and select one coefficient per method, direction, and strategy using CIFAR-100 validation labels. Each coefficient is then held fixed across the eight vision downstream tasks.

\subsection{Dataset Details}
\label{app:impl_datasets}
We evaluate the transferability of our approach across a heterogeneous collection of vision benchmarks spanning several recognition domains, including satellite imagery, traffic signs, handwritten and natural digits, textures, fine-grained object categories, and scene understanding:
\begin{itemize}
    \item \textbf{EuroSAT~\citep{eurosat}.} A land-use and land-cover recognition benchmark derived from Sentinel-2 satellite imagery. It contains approximately 27,000 images grouped into 10 semantic classes.
    \item \textbf{GTSRB~\citep{gtsrb}.} The German Traffic Sign Recognition Benchmark is a traffic-sign classification dataset comprising 51,839 images distributed over 43 sign categories.
    \item \textbf{SVHN~\citep{svhn}.} The Street View House Numbers dataset targets digit recognition in natural images. It contains 73,257 images of numerical characters extracted from Google Street View, covering the 10 digit classes from 0 to 9.
    \item \textbf{RESISC45~\citep{resics45}.} A remote-sensing scene recognition benchmark built from satellite and aerial imagery, with 31,500 images belonging to 45 scene categories.
    \item \textbf{DTD~\citep{dtd}.} The Describable Textures Dataset focuses on visual texture recognition and includes 5,640 images organized into 47 texture classes.
    \item \textbf{Cars~\citep{cars}.} A fine-grained visual recognition benchmark designed to distinguish different car types according to attributes such as model, manufacturer, and production year. The dataset contains 16,185 images spanning 196 categories.
    \item \textbf{MNIST~\citep{mnist}.} A standard handwritten-digit recognition benchmark containing 70,000 grayscale images of digits from 0 to 9, collected from multiple writers and divided into 10 classes.
    \item \textbf{SUN397~\citep{sun397}.} A large-scale scene recognition benchmark comprising 108,754 images assigned to 397 diverse scene categories.
\end{itemize}

\minisection{Language: IFEval.} We evaluate instruction following with IFEval~\citep{zhou2023instruction} through the LM Evaluation Harness~\citep{gao2024harness}, using zero-shot text generation. Each prompt contains one or more instructions with automatically verifiable constraints, such as a required output format, word count, or keyword. The generated response is checked against each constraint without a model-based judge. Instruction-level accuracy is the fraction of individual instructions satisfied across all prompts; prompt-level accuracy is the fraction of prompts for which every instruction is satisfied. Strict evaluation checks the original response. Loose evaluation also checks variants with asterisks or the first and/or last line removed, reducing penalties from incidental formatting or introductory and closing text. Combining the two aggregation levels with strict and loose checks yields the four metrics in~\cref{tab:qwen-ifeval}: instruction strict/loose (IS/IL) and prompt strict/loose (PS/PL).

\section{Experiments across different pre-training datasets}
\label{app:different_pretrain}
We transfer B/16 from LAION (\texttt{laion2b\_s34b\_b88k}) to L/14 from DataComp (\texttt{datacomp\_xl\_s13b\_b90k}). OTLA has the highest accuracy and lowest Procrustes error with both methods (\cref{tab:different-pretraining}). For each layer matching strategy, we compute the average Procrustes error as the squared alignment residual divided by the number of observations and the reconstructed feature dimension. We then average the error across layers, roles and eight downstream tasks, and compare it with the average test accuracy. In~\cref{app:aa_matching_error} we analyze the link between Procrustes residual and transfer performance.

\begin{table}[!t]
\caption{\textbf{Different pre-training sources.} B/16 (LAION) $\to$ L/14 (DataComp). Mean test accuracy (\%) and Procrustes error over eight tasks. Target zero-shot accuracy: 73.86\%.\\}
\label{tab:different-pretraining}
\centering
\small
\setlength{\tabcolsep}{4pt}
\resizebox{\linewidth}{!}{%
\begin{tabular}{llrrrrr}
\toprule
Method & Metric & Block Extension & Random & Nearest Depth & Kernel & \otla \\
\midrule
\multirow{2}{*}{Theseus} & Accuracy (\%) & 74.29 & 74.97 & \underline{77.93} & 77.10 & \textbf{81.44} \\
 & Procrustes error & 1.94 & 1.63 & 1.49 & \underline{1.27} & \textbf{1.05} \\
\midrule
\multirow{2}{*}{BiCo} & Accuracy (\%) & 74.99 & 83.62 & \underline{86.70} & 85.94 & \textbf{87.42} \\
 & Procrustes error & 1.82 & 1.47 & 0.68 & \underline{0.66} & \textbf{0.57} \\
\bottomrule
\end{tabular}}
\end{table}

\section{Additional Ablations \& Analyses}
\label{app:ablations}

\subsection{Sensitivity Analysis to Regularization and Cumulative Selection}
\label{app:aa_sensitivity}
\begin{figure}
    \centering
    \includegraphics[width=0.62\linewidth]{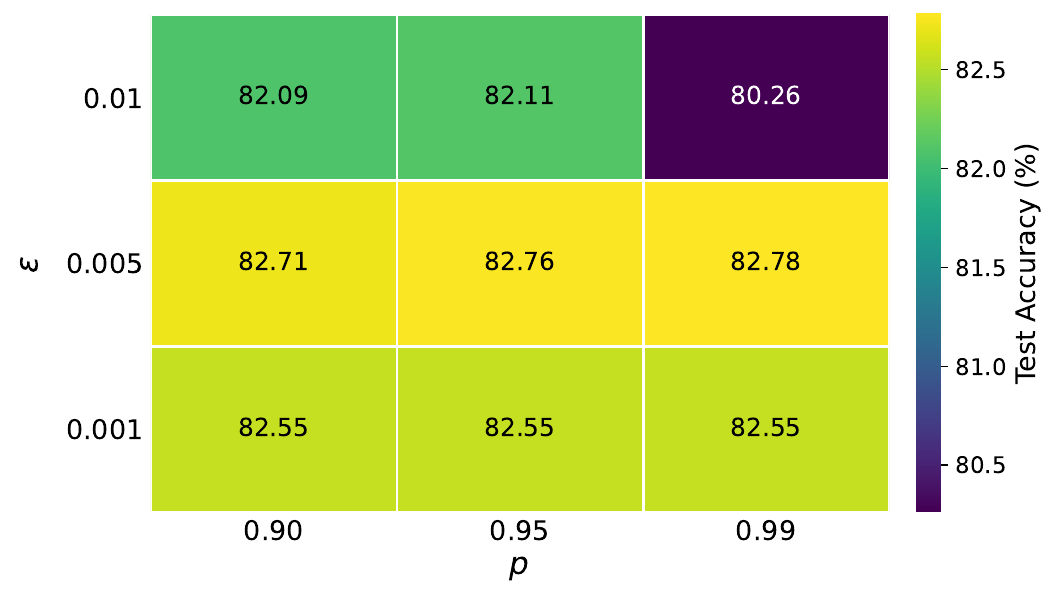}
    \caption{\textbf{Sensitivity to $\epsilon$ OT regularization and cumulative threshold $p$.} Mean test accuracy for Theseus with \otla{} on ViT-B/16 $\rightarrow$ ViT-L/14 across eight tasks, varying $\varepsilon$ and $p$. Performance remains stable across the considered values, indicating limited sensitivity to these hyperparameters.}
    \label{fig:otla-sensitivity}
\end{figure}

We study the interaction between the regularization coefficient $\varepsilon$ and the cumulative threshold $p$ for Theseus with \otla{} on ViT-B/16 $\rightarrow$ ViT-L/14. \Cref{fig:otla-sensitivity} reports mean accuracy across the eight tasks for $\varepsilon\in\{0.001, 0.005, 0.01\}$ and $p\in\{0.9, 0.95, 0.99\}$. Overall, performance remains stable throughout the explored range, indicating that \otla{} is robust to these hyperparameters and requires little to no tuning for $\varepsilon\in[0.001,0.01]$ and $p\in[0.9,0.99]$. We fix $(\varepsilon,p)=(0.005,0.99)$ across all the vision experiments; tuning these hyperparameters separately for each setting could potentially yield further improvements.

\subsection{Role-specific Correspondences}
\label{app:aa_role_correspondences}

\Cref{tab:otla_grouping_ablation} tests whether computational roles benefit from separate correspondence plans (see Section~\ref{sec:many-to-one-matching} for role definitions). Our default formulation solves a separate OT problem for each role. In contrast, the shared variant averages the CKA matrices of query, key, value, attention output, and both MLP projections, and solves a single OT problem whose correspondences are shared across roles.

Role-specific plans improve the mean in both expansion and compression, by $0.72$ and $0.36$ points, respectively. The gains occur across most tasks, although they are not uniform, with MNIST notably favoring shared correspondences under compression. These results support allowing different computational roles to learn distinct correspondences across depth, while also showing that a shared plan remains competitive.

\begin{table*}
\caption{\textbf{Role-specific correspondence ablation.} Test accuracy (\%) for Theseus with OTLA on ViT-B/16 $\leftrightarrow$ ViT-L/14 using $\mathcal{B}=10$, comparing a single correspondence plan shared across transformer parameter roles with independent role-specific transport plans. AVG is the unweighted mean across the eight tasks, and per-task gains are measured relative to the shared-plan variant. \\}
\label{tab:otla_grouping_ablation}
\centering
\resizebox{\linewidth}{!}{%
    \begin{tabular}{cl *{9}{c}}
        \toprule
            \textbf{Direction} & \textbf{Grouping strategy} & \textbf{EUROSAT} & \textbf{SVHN} & \textbf{GTSRB} & \textbf{RESISC45} & \textbf{DTD} & \textbf{CARS} & \textbf{MNIST} & \textbf{SUN397} & \textbf{AVG} \\
        \midrule
            \multirow{2}{*}{B$\rightarrow$L}
                & Shared plan across roles &
                    88.44 & 84.83 & 76.54 & 75.77 & 67.38 & 92.97 & 96.37 & 74.17 & 82.06 \deltazero \\
                & \ourcell{Independent role (ours)} &
                \ourcell{89.14} & \ourcell{85.08} & \ourcell{77.25} & \ourcell{76.07} & \ourcell{71.63} & \ourcell{92.99} & \ourcell{96.07} & \ourcell{73.98} & \ourcell{\textbf{82.78 \deltapos{0.72}}} \\
        \midrule
            \multirow{2}{*}{L$\rightarrow$B}
                & Shared plan across roles &
                    72.55 & 79.65 & 62.17 & 70.76 & 59.04 & 89.17 & 92.40 & 70.42 & 74.52 \deltazero \\
                & \ourcell{Independent role (ours)} &
                    \ourcell{76.83} & \ourcell{79.65} & \ourcell{62.93} & \ourcell{71.92} & \ourcell{60.34} & \ourcell{88.99} & \ourcell{87.97} & \ourcell{70.41} & \ourcell{\textbf{74.88 \deltapos{0.36}}} \\
        \bottomrule
    \end{tabular}}
\end{table*}

\subsection{Independent Assignment versus Optimal Transport}
\label{app:aa_cost_vs_ot}
We investigate whether the benefit of jointly optimizing layer correspondences also holds under compression. As shown in \cref{tab:otla_cost_ablation-L14B16}, \otla{} improves the average accuracy over independent cost-based assignment by 3.92 points. This is consistent with the expansion results in the main paper, supporting joint optimization of layer correspondences across both transport directions.

\begin{table*}[t]
\caption{\textbf{Independent assignment versus optimal transport.} Test accuracy (\%) for Theseus on ViT-L/14 $\rightarrow$ ViT-B/16 with $\mathcal{B}=10$, comparing OTLA with an independent cost-based assignment that retains the same matching cost and cumulative sparsification rule but does not jointly couple source and target layers through optimal transport. Reported gains are relative to the cost only assignment. \\}
\label{tab:otla_cost_ablation-L14B16}
\centering
\resizebox{\linewidth}{!}{%
    \begin{tabular}{c *{9}{c}}
        \toprule
        \textbf{Setting} & \textbf{EUROSAT} & \textbf{SVHN} & \textbf{GTSRB} & \textbf{RESISC45} & \textbf{DTD} & \textbf{CARS} & \textbf{MNIST} & \textbf{SUN397} & \textbf{AVG} \\
        \midrule
        Cost Only & 65.23 & 70.24 & 64.55 & 70.18 & 57.51 & 88.89 & 80.89 & 70.22 & 70.96 \deltazero \\
        \ourrow
        OTLA & 76.83 & 79.65 & 62.93 & 71.92 & 60.34 & 88.99 & 87.97 & 70.41 & \textbf{74.88 \deltapos{3.92}} \\
        \bottomrule
    \end{tabular}}
\end{table*}

\subsection{Local Kernel Alternatives}
\label{app:aa_kernel_ablation}
\Cref{tab:otla_kernel_ablation} tests whether a fixed local average is sufficient by varying its neighborhood size and weighting. Gaussian weighting improves the mean over uniform weighting at both reported sizes. Increasing the Gaussian neighborhood from four to six layers changes the mean only slightly, and both remain below full \otla{} in \cref{tab:otla_cka_vs_depth_ablation}. These results support adapting the correspondence weights beyond a fixed depth-based kernel; the reported sizes alone do not establish a plateau for larger neighborhoods.
\begin{table*}[t]
\caption{\textbf{OTLA kernel ablation.} Test accuracy (\%) for uniform and Gaussian kernels of size 4 and 6. AVG is the unweighted mean across the eight tasks. \\}
\label{tab:otla_kernel_ablation}
\centering
\resizebox{\linewidth}{!}{%
    \begin{tabular}{cc *{9}{c}}
        \toprule
            \textbf{Kernel size} & \textbf{Kernel type} & \textbf{EUROSAT} & \textbf{SVHN} & \textbf{GTSRB} & \textbf{RESISC45} & \textbf{DTD} & \textbf{CARS} & \textbf{MNIST} & \textbf{SUN397} & \textbf{AVG} \\
        \midrule
            \multirow{2}{*}{4} & Uniform & 73.21 & 80.78 & 68.80 & 73.76 & 66.43 & 93.02 & 96.01 & 73.57 & 78.20 \\
             & Gaussian & \textbf{84.36} & \textbf{84.84} & 68.73 & \textbf{75.06} & 68.20 & 93.02 & \textbf{96.88} & 73.84 & 80.62 \\
        \midrule
            \multirow{2}{*}{6} & Uniform & 75.72 & 75.97 & 67.02 & 73.23 & 66.43 & \textbf{93.04} & 93.03 & 73.61 & 77.26 \\
             & Gaussian & 82.55 & 84.70 & \textbf{70.49} & 74.62 & \textbf{69.27} & \textbf{93.04} & 96.68 & \textbf{74.19} & \textbf{80.69} \\
        \bottomrule
    \end{tabular}}
\end{table*}

\subsection{Extended Analysis of the Optimal Transport Plan}
\label{app:aa_ot_plan}

We extend the transport-plan analysis in the main paper to all eight vision tasks, considering query projections for both ViT-B/16 $\rightarrow$ ViT-L/14 expansion and ViT-L/14 $\rightarrow$ ViT-B/16 compression.

\begin{figure}[t]
    \centering
    \includegraphics[width=1\linewidth]{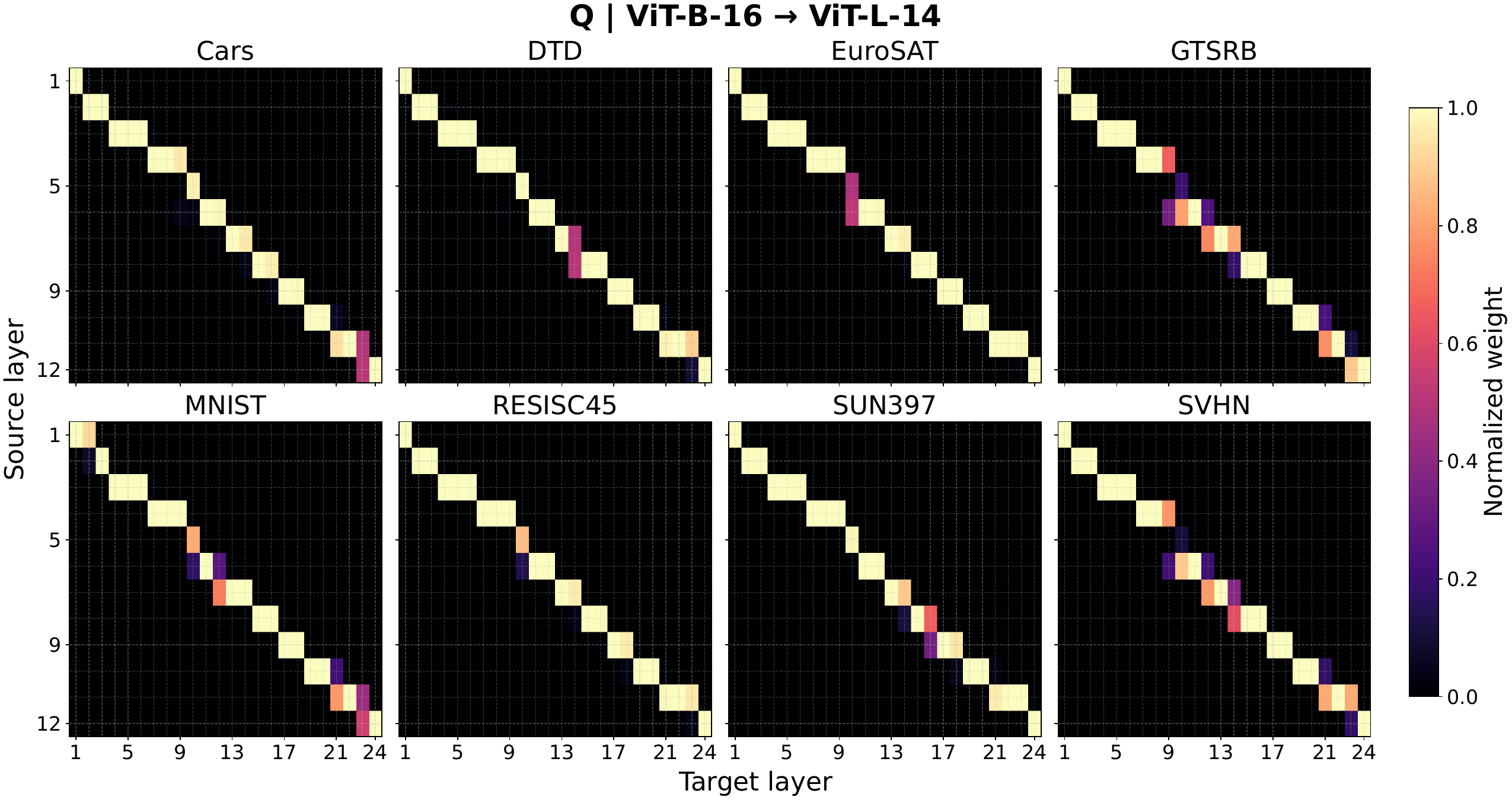}
    \caption{
    \textbf{OTLA correspondences under model expansion.}
    Correspondence weights for query projections across the eight vision tasks for ViT-B/16 $\rightarrow$ ViT-L/14. Brighter cells indicate larger weights. The plans preserve a global depth-ordered structure while frequently reusing the same source layer across multiple consecutive target layers.
    }
    \label{fig:ot_all_q_direct}
\end{figure}

\Cref{fig:ot_all_q_direct} shows the learned correspondences in the expansion setting. Across datasets, the transport plans exhibit a consistent depth-ordered structure, with most of the mass concentrated around mappings that preserve the relative progression through the network. Since the target model contains more layers than the source, the same source representation is frequently reused across multiple consecutive target layers, resulting in characteristic horizontal bands. At the same time, their exact extent and weight vary across tasks, showing that the learned correspondence is not a fixed depth-based assignment but adapts to the representations induced by each dataset.

\begin{figure}[t]
    \centering
    \includegraphics[width=1\linewidth]{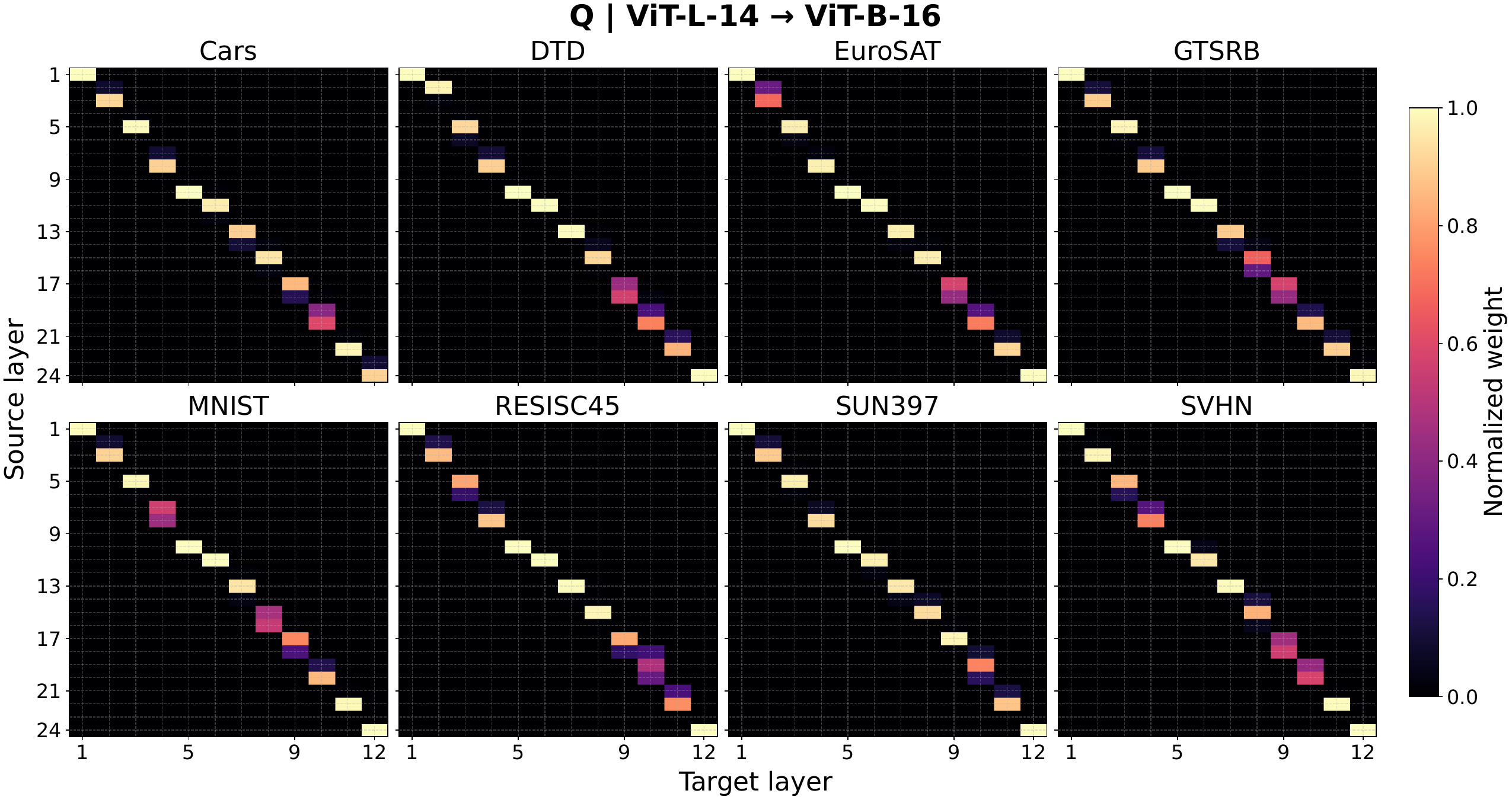}
    \caption{
    \textbf{OTLA correspondences under model compression.}
    Correspondence weights for query projections across the eight vision tasks for ViT-L/14 $\rightarrow$ ViT-B/16. Brighter cells indicate larger weights. Multiple neighboring source layers can contribute to the same target layer while the correspondence retains a clear global depth ordering.
    }
    \label{fig:ot_all_q_inverse}
\end{figure}

\Cref{fig:ot_all_q_inverse} reports the corresponding analysis under compression. The global depth ordering remains visible across all tasks, but the geometry of the correspondence changes because a larger set of source layers must be mapped to a smaller number of target layers. Consequently, multiple neighboring source layers can contribute to the same target, producing vertically distributed correspondences, particularly in intermediate and deeper portions of the network. As in expansion, the precise allocation varies across datasets while retaining the same overall hierarchical organization.

\subsection{CKA and Procrustes Residuals across Computational Roles}
\label{app:aa_procrustes_residual}

\begin{figure}
    \centering
    \includegraphics[width=1\linewidth]{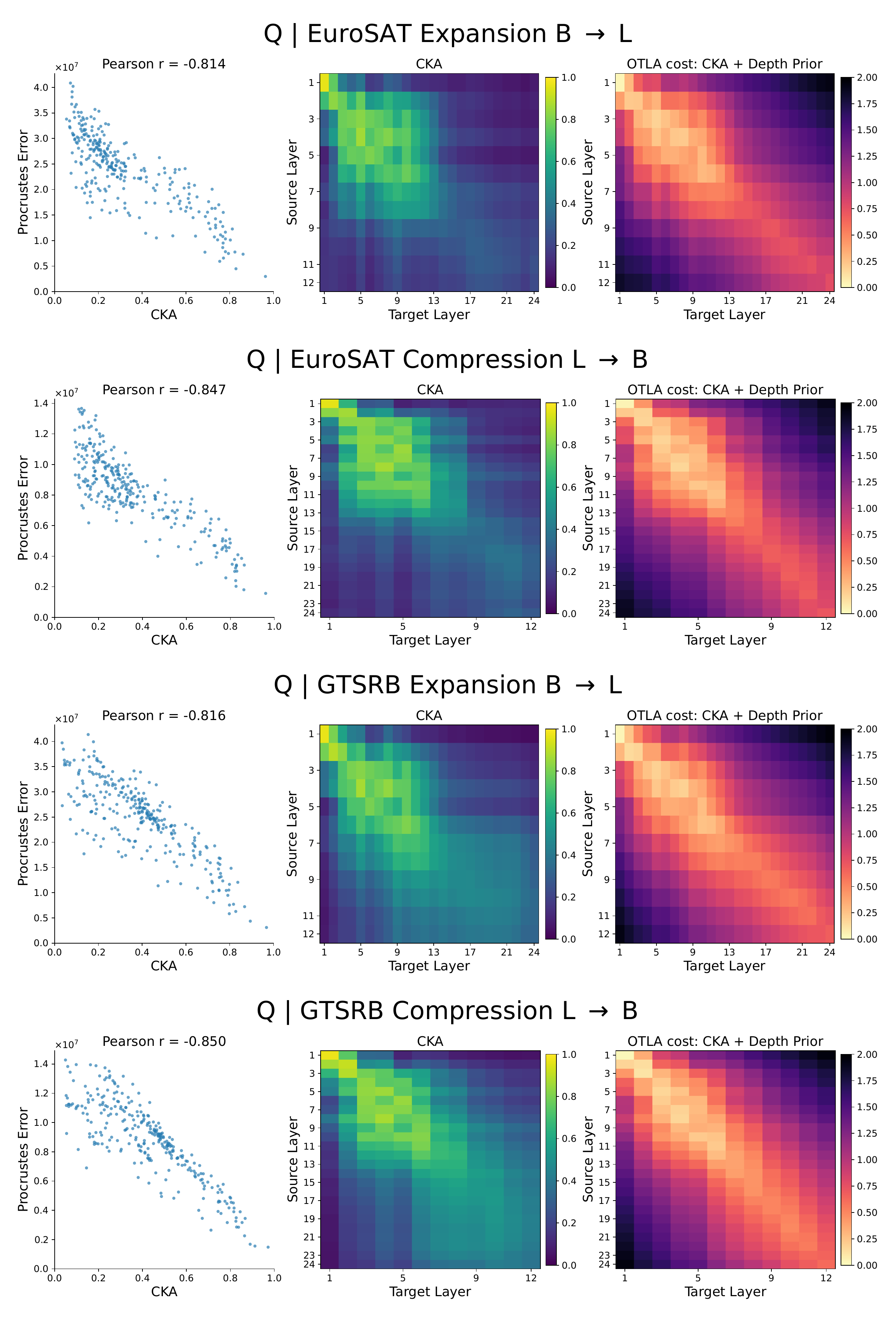}
    \caption{
    \textbf{Procrustes residual analysis across transport directions.}
    Relationship between CKA similarity and Procrustes residual for query projections on EuroSAT and GTSRB under ViT-B/16 $\leftrightarrow$ ViT-L/14 transport.
    Higher CKA consistently corresponds to lower Procrustes residual, with slightly stronger negative correlations under compression.
    While CKA alone produces broad regions of comparable similarity, incorporating the relative-depth prior yields a more structured OTLA cost that better differentiates candidate layer correspondences.
    }
    \label{fig:motivation_Q_direct_inverse}
\end{figure}

\Cref{fig:otla-plan} in the main paper motivates the design of the OTLA cost by examining the relationship between representational similarity and alignment quality on SVHN for ViT-B/16 $\rightarrow$ ViT-L/14.
\Cref{fig:motivation_Q_direct_inverse} extends this analysis to the query projections of EuroSAT and GTSRB, considering both model expansion (ViT-B/16 $\rightarrow$ ViT-L/14) and compression (ViT-L/14 $\rightarrow$ ViT-B/16).

Across all settings, CKA exhibits a strong negative correlation with the Procrustes residual, indicating that representations with higher similarity generally require a smaller orthogonal alignment correction.
This relationship is consistent across datasets and transport directions, with Pearson correlations of $-0.814$ and $-0.816$ for expansion on EuroSAT and GTSRB, respectively, and slightly stronger correlations of $-0.847$ and $-0.850$ under compression.
At the same time, the CKA matrices contain broad regions of similarly high similarity, making layer correspondences potentially ambiguous when CKA is used alone.
Incorporating the relative-depth prior into the OTLA cost introduces additional structure, helping discriminate among otherwise similarly plausible correspondences.

\begin{figure}
    \centering
    \includegraphics[width=1\linewidth]{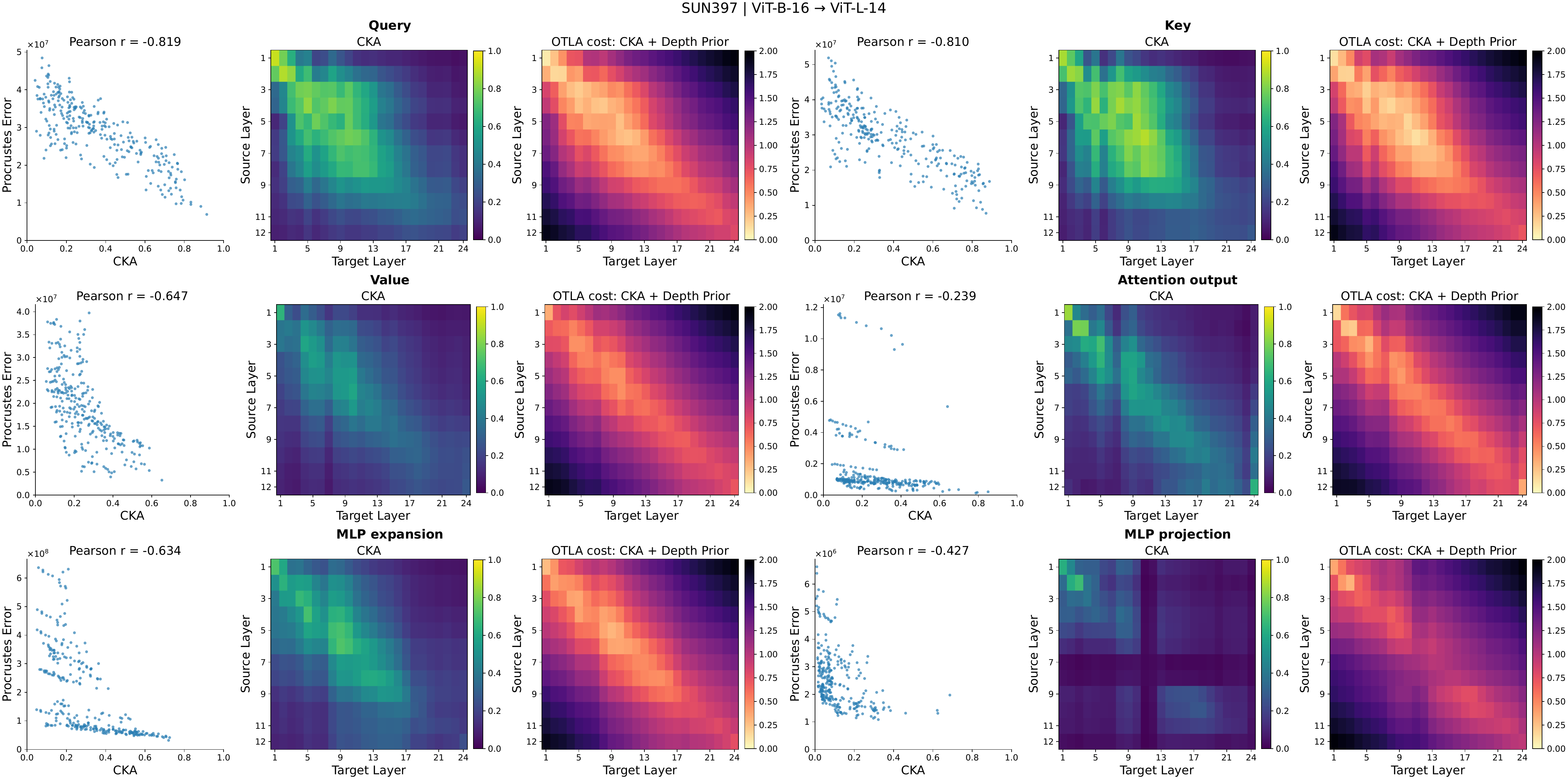}
    \caption{
    \textbf{Role-wise Procrustes residual analysis.}
    Relationship between CKA similarity, Procrustes residual, and the resulting OTLA cost for the query, key, value, attention-output, MLP-expansion, and MLP-projection roles on SUN397 under ViT-B/16 $\rightarrow$ ViT-L/14 transport.
    The strength of the CKA--Procrustes relationship varies substantially across roles, from strong negative correlations for query and key to weaker correlations for attention output and MLP projection.
    These differences motivate computing correspondences independently for each role rather than enforcing a single block-level layer assignment.
    }
    \label{fig:motivation_all_sun_direct}
\end{figure}

The analysis above focuses on query projections.
\Cref{fig:motivation_all_sun_direct} further examines all linear roles of the transformer block on SUN397 for ViT-B/16 $\rightarrow$ ViT-L/14.
The strength of the relationship between CKA and Procrustes residual varies substantially across roles: query and key exhibit the strongest negative correlations ($r=-0.819$ and $r=-0.810$), while value and MLP expansion retain substantial correlations ($r=-0.647$ and $r=-0.634$).
In contrast, attention output and MLP projection show considerably weaker relationships ($r=-0.239$ and $r=-0.427$, respectively).
This role-dependent behavior further motivates OTLA's role-wise formulation: different projections exhibit distinct similarity and alignability patterns and can therefore induce different layer correspondences.
Transporting an entire transformer block according to a single shared correspondence would discard this role-specific information, as further analyzed in \Cref{app:aa_role_correspondences}.

\clearpage
\subsection{Procrustes Residual and Downstream Accuracy across Matching Strategies}
\label{app:aa_matching_error}
\begin{figure}[t]
\centering
\includegraphics[width=\linewidth]{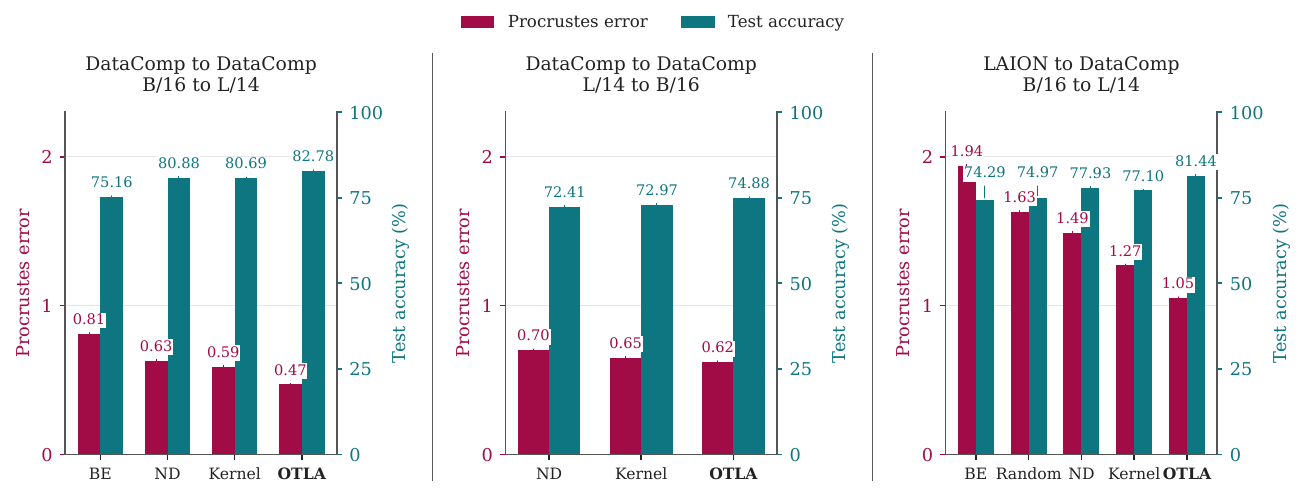}
\caption{\textbf{Procrustes error and test accuracy by layer matching.} Paired bars show the mean Procrustes error (red, left axis) and test accuracy (green, right axis) for each strategy, using Theseus across eight tasks. The error is the squared alignment residual per observation and reconstructed feature. Left and center: expansion and compression within DataComp. Right: expansion from LAION to DataComp. BE denotes Block Extension; ND denotes Nearest Depth. OTLA achieves the lowest error and highest accuracy in all three settings.}
\label{fig:matching-error-accuracy}
\end{figure}

Here we extend \cref{app:aa_procrustes_residual} by comparing Procrustes error with downstream accuracy across matching strategies. For each fitted Procrustes map $R^{\star}$, with $\star \in \{\mathrm{in},\mathrm{out}\}$, we compute the Procrustes error as $\|X^{\star}R^{\star}-Y^{\star}\|_F^2/(m \cdot d_T^{\star})$ for expansion and $\|Y^{\star}(R^{\star})^\top-X^{\star}\|_F^2/(m \cdot d_S^{\star})$ for compression, following~\cref{eq:procrustes}. Here $X^{\star}$ and $Y^{\star}$ contain the corresponding source and target activations for the same $m$ observations, and $d_T^{\star}$ and $d^{\star}_S$ are the target and source feature dimensions, respectively. We normalize each map separately, average over all input and output maps within each task, and report the unweighted mean across tasks. \Cref{fig:matching-error-accuracy} shows Theseus results for expansion and compression with DataComp checkpoints, and for expansion from LAION to DataComp. See~\cref{tab:matching-error-accuracy,tab:different-pretraining} for detailed numerical results.

Transfer across pre-training sources has higher errors than transfer within DataComp. OTLA has the lowest Procrustes error and highest accuracy in all three settings. This suggests that better alignment is associated with more effective transfer.
The lower Procrustes residuals also suggests that OTLA identifies layer correspondences that better satisfy the approximate alignment assumption underlying Procrustes-based re-basin methods.

\begin{table}[t]
\centering
\small
\caption{\textbf{Matching quality within the same pre-training source.} Theseus with DataComp checkpoints, averaged across eight tasks. BE is not usable for compression. Random errors were not reported for this setting.\\}
\label{tab:matching-error-accuracy}
\begin{tabular}{llrrrr}
\toprule
\textbf{Direction} & \textbf{Metric} & \textbf{Block Extension} & \textbf{Nearest Depth} & \textbf{Kernel} & \textbf{\otla} \\
\midrule
\multirow{2}{*}{B$\to$L} & Procrustes error & 0.81 & 0.63 & 0.59 & \textbf{0.47} \\
 & Accuracy (\%) & 75.16 & 80.88 & 80.69 & \textbf{82.78} \\
\midrule
\multirow{2}{*}{L$\to$B} & Procrustes error & -- & 0.70 & 0.65 & \textbf{0.62} \\
 & Accuracy (\%) & -- & 72.41 & 72.97 & \textbf{74.88} \\
\bottomrule
\end{tabular}
\end{table}

\subsection{Stability of Relaxed OT Across Calibration Sets}
\label{app:aa_marginal_stability}
We compare balanced and relaxed OT with Theseus using the same three calibration resamples in each direction. Each resample is obtained by sampling a different calibration set using a different seed. We measure normalized entropy before cumulative selection:
\begin{equation}
\mathcal{H}_j=-\frac{1}{\log|\mathcal{S}_r|}\sum_{i\in\mathcal{S}_r}w_{ij}\log w_{ij},
\label{eq:normalized-plan-entropy}
\end{equation}
where $w_{ij}$ are the correspondence weights in \cref{eq:correspondence-weights}.

We average the entropy over target layers, then roles and tasks. This measures weight dispersion independently of transported mass: zero denotes a single-source assignment and one denotes uniform weights. Argmax agreement is the percentage of target layers whose highest-weight source is unchanged across resamples. \Cref{tab:marginal-stability} reports mean and standard deviation across resamples. Relaxation increases entropy in both directions, allowing more source layers to contribute. Argmax agreement remains above 96\%, so the dominant matches are stable. Mean accuracy also improves in both directions.

\begin{table}[t]
\centering
\small
\caption{\textbf{Balanced versus relaxed OT across calibration resamples.} Theseus on B/16 $\leftrightarrow$ L/14. Results are mean $\pm$ standard deviation over three resamples.\\}
\label{tab:marginal-stability}
\begin{tabular}{llccc}
\toprule
\textbf{Direction} & \textbf{Solver} & \textbf{Normalized entropy} & \textbf{Argmax agreement (\%)} & \textbf{Mean accuracy (\%)} \\
\midrule
\multirow{2}{*}{B$\to$L} & Balanced & $0.0200\pm0.000134$ & $98.57\pm0.18$ & $81.24\pm0.86$ \\
 & Relaxed & $0.0282\pm0.000114$ & $97.87\pm0.05$ & $\mathbf{82.30\pm0.88}$ \\
\midrule
\multirow{2}{*}{L$\to$B} & Balanced & $0.0233\pm0.000341$ & $98.50\pm0.50$ & $74.21\pm0.27$ \\
 & Relaxed & $0.0860\pm0.000313$ & $96.59\pm0.10$ & $\mathbf{74.72\pm0.65}$ \\
\bottomrule
\end{tabular}
\end{table}

\subsection{Aggregate then Align versus Align then Aggregate}
\label{app:aa_aggregation_order}
Matching computational roles does not ensure that features share a basis across depths. Aggregating source activations and updates before alignment may therefore cause cancellation. We test an alternative that first aligns each selected source layer to the target, then aggregates the transported updates. With the same OTLA weights, Eq.~\ref{eq:otla-rebasin} becomes:
\begin{equation}
\hat\tau^{\mathrm{align\ first}}_{T,j}
=\sum_{i\in\mathcal S_r}w_{ij}
\bigl(R^{\mathrm{out}}_{i\to j}\bigr)^\top\tau_{S,i}R^{\mathrm{in}}_{i\to j}.
\label{eq:align-then-aggregate}
\end{equation}
\Cref{tab:aggregation-order} compares this variant with our default aggregate-then-align procedure under Theseus. Their mean accuracies are close in expansion (82.70\% versus 82.78\%). OTLA is 0.67 points better in compression (74.88\% versus 74.21\%), though individual tasks favor different orders. Aligning first also requires separate Procrustes fits for each selected source-target pair, requiring much more compute time as OTLA fits one input and one output map per target layer. These results support our choice in the tested settings, while leaving other aggregation strategies for future work.

\begin{table}[t]
\centering
\caption{\textbf{Order of aggregation and alignment.} Theseus test accuracy (\%) with the same transport weights. Parentheses give the reported gains over target zero-shot accuracy. Best per-task results within each direction are bold.\\}
\label{tab:aggregation-order}
\resizebox{\linewidth}{!}{%
\begin{tabular}{ll*{9}{r}}
\toprule
\textbf{Direction} & \textbf{Method} & \textbf{CARS} & \textbf{DTD} & \textbf{EUROSAT} & \textbf{GTSRB} & \textbf{MNIST} & \textbf{RESISC45} & \textbf{SVHN} & \textbf{SUN397} & \textbf{AVG} \\
\midrule
\multirow{3}{*}{B$\to$L} & Target zero-shot & \textbf{93.02} & 66.37 & 72.51 & 58.55 & 86.64 & 72.54 & 67.73 & 73.55 & 73.86 \deltazero \\
 & Align then aggregate & 92.98 & \textbf{73.35} & 88.93 & \textbf{78.55} & 93.51 & 74.62 & \textbf{85.48} & \textbf{74.19} & 82.70 \deltapos{8.83} \\
 & Aggregate then align (OTLA) & 92.99 & 71.63 & \textbf{89.14} & 77.25 & \textbf{96.07} & \textbf{76.07} & 85.08 & 73.98 & \textbf{82.78 \deltapos{8.92}} \\
\midrule
\multirow{3}{*}{L$\to$B} & Target zero-shot & 88.88 & 57.45 & 55.88 & 55.21 & 76.48 & 69.19 & 62.58 & 70.01 & 66.96 \deltazero \\
 & Align then aggregate & 88.93 & \textbf{64.48} & 67.78 & 62.71 & \textbf{88.94} & \textbf{72.84} & 77.40 & \textbf{70.58} & 74.21 \deltapos{7.25} \\
 & Aggregate then align (OTLA) & \textbf{88.99} & 60.34 & \textbf{76.83} & \textbf{62.93} & 87.97 & 71.92 & \textbf{79.65} & 70.41 & \textbf{74.88 \deltapos{7.92}} \\
\bottomrule
\end{tabular}}
\end{table}

\subsection{Wall Time and Peak Memory Usage}
\label{app:aa_resources}
We measure single-task B$\to$L and B$\to$H transfer on a single RTX 4090 GPU, using our unoptimized implementation built on \texttt{merge-and-rebase}~\citep{panariello2026merge_and_rebase}. \Cref{tab:wall-time} separates activation extraction, CKA and matching, OT solving, Procrustes alignment, and merge construction. It reports means and standard deviations. Source depth is 12 blocks; target depth increases from 24 to 32 blocks, from ViT-L to ViT-H.

\begin{table}[t]
\centering
\small
\caption{\textbf{Wall time by phase.} Seconds (mean $\pm$ standard deviation) for single-task transfer with Theseus on one RTX 4090. Relative runtime is measured against Nearest Depth in each direction.}
\label{tab:wall-time}
\setlength{\tabcolsep}{5pt}
\resizebox{\linewidth}{!}{%
\begin{tabular}{llccc}
\toprule
\textbf{Direction} & \textbf{Phase} & \textbf{Nearest Depth} & \textbf{Block Extension} & \textbf{\otla} \\
\midrule
\multirow{8}{*}{B$\to$L} & Block Extension & -- & $5.54\pm0.47$ & -- \\
 & Activation extraction & $383.47\pm3.16$ & $422.53\pm33.13$ & $383.47\pm2.15$ \\
 & CKA + matching & -- & -- & $57.07\pm0.39$ \\
 & OT solver & -- & -- & $(5.96\pm0.157)\times10^{-3}$ \\
 & Theseus Procrustes & $248.71\pm2.34$ & $270.54\pm0.77$ & $274.96\pm0.71$ \\
 & Merge construction & $1.67\pm0.03$ & $1.67\pm0.03$ & $1.67\pm0.03$ \\
 & \textbf{Total (s)} & $\mathbf{633.85\pm5.26}$ & $\mathbf{700.28\pm34.81}$ & $\mathbf{717.17\pm2.93}$ \\
 & \textbf{Relative runtime} & $1.00\times$ & $1.10\times$ & $1.13\times$ \\
\midrule
\multirow{8}{*}{B$\to$H} & Block Extension & -- & $6.57\pm0.06$ & -- \\
 & Activation extraction & $612.80\pm2.02$ & $618.67\pm2.03$ & $612.80\pm2.06$ \\
 & CKA + matching & -- & -- & $92.38\pm0.34$ \\
 & OT solver & -- & -- & $(6.91\pm0.038)\times10^{-3}$ \\
 & Theseus Procrustes & $404.25\pm1.82$ & $440.91\pm1.22$ & $455.82\pm2.04$ \\
 & Merge construction & $2.27\pm0.03$ & $2.27\pm0.03$ & $2.27\pm0.03$ \\
 & \textbf{Total (s)} & $\mathbf{1019.32\pm1.94}$ & $\mathbf{1068.42\pm2.67}$ & $\mathbf{1163.27\pm3.65}$ \\
 & \textbf{Relative runtime} & $1.00\times$ & $1.05\times$ & $1.14\times$ \\
\bottomrule
\end{tabular}}
\end{table}

OTLA takes 2.4\% and 8.9\% longer than Block Extension for B$\to$L and B$\to$H. Relative to Nearest Depth, the overhead is 13.1\% and 14.1\%. OTLA reuses calibration activations, with no extra forward passes. Its weighted aggregation adds about 26 and 52 seconds to Procrustes relative to Nearest Depth. CKA and matching take 57--92 seconds; the OT solver takes only 6--7 milliseconds. Merge construction has the same measured cost for all three strategies.

\begin{table}[t]
\centering
\small
\caption{\textbf{Peak memory.} RAM and VRAM in GiB (mean $\pm$ standard deviation) for the runs in \cref{tab:wall-time}.\\}
\label{tab:peak-memory}
\begin{tabular}{llccc}
\toprule
\textbf{Direction} & \textbf{Memory (GiB)} & \textbf{Nearest Depth} & \textbf{Block Extension} & \textbf{\otla} \\
\midrule
\multirow{2}{*}{B$\to$L} & Peak RAM & $33.64\pm0.17$ & $39.96\pm0.03$ & $38.10\pm0.15$ \\
 & Peak VRAM & $4.75\pm0.00$ & $6.26\pm0.00$ & $5.91\pm0.00$ \\
\midrule
\multirow{2}{*}{B$\to$H} & Peak RAM & $52.49\pm0.21$ & $60.27\pm0.32$ & $57.11\pm0.12$ \\
 & Peak VRAM & $9.13\pm0.00$ & $11.17\pm0.00$ & $9.57\pm0.00$ \\
\bottomrule
\end{tabular}
\end{table}

As shown in \cref{tab:peak-memory}, OTLA uses less peak memory than Block Extension: RAM falls by 4.7--5.2\% and VRAM by 5.6--14.3\%. Its peak memory remains above Nearest Depth.

\section{Calibration Budget Analysis}
\label{app:calibration-budget}

We vary $\mathcal{B}$ for ViT-B/16 $\leftrightarrow$ ViT-L/14 and ViT-B/16 $\leftrightarrow$ ViT-H/14 to determine whether the benefits of learned layer correspondences depend on a large calibration set. \Cref{tab:scalability_b16_to_l14,tab:scalability_b16_to_h14,tab:scalability_l14_to_b16,tab:scalability_h14_to_b16} report all task-wise results at each budget, including the $\mathcal{B}=10$ reference. These experiments measure sensitivity to calibration data, rather than wall-clock or memory scalability.

\subsection{Expansion}
\label{app:cb_expansion}
\Cref{tab:scalability_b16_to_l14,tab:scalability_b16_to_h14} shows that \otla{} remains effective with limited calibration data. With Theseus, it outperforms the strongest heuristic at all reported budgets, with larger gains as the budget increases, particularly for B$\rightarrow$L. OTLA also improves performance within BiCo. The advantage is smaller at low budget but becomes clearer with additional calibration data, especially for B$\rightarrow$H.

\subsection{Compression}
\label{app:cb_compression}
\Cref{tab:scalability_l14_to_b16,tab:scalability_h14_to_b16} show that \otla{} also remains effective under compression with limited calibration data. For L$\rightarrow$B, the gains over the strongest heuristic are modest with Theseus but consistent and larger with BiCo. For the more challenging H$\rightarrow$B setting, \otla{} provides clearer improvements, particularly as the calibration budget increases. These results indicate that learned correspondences remain useful even with few calibration batches.

\begin{table*}[t]
\caption{\textbf{Scalability: B/16 to L/14.} Task-vector transport from a ViT-B/16 model to a ViT-L/14 model, both pre-trained on \texttt{DataComp-XL}. This setting involves simultaneous depth and width mismatches. We compare different layer-matching strategies within Theseus and BiCo across different calibration budgets $\mathcal{B}$. $\Delta$Acc denotes the average accuracy improvement over the zero-shot baseline of the target model $\theta_B$.}
\label{tab:scalability_b16_to_l14}
\centering
\resizebox{\linewidth}{!}{
    \begin{tabular}{lll *{9}{c}}
        \toprule
            \textbf{Model} & \textbf{Layer Matching} & \multicolumn{1}{c}{$\mathcal{B}$} &
            \textbf{EUROSAT} & \textbf{SVHN} & \textbf{GTSRB} & \textbf{RESISC45} & \textbf{DTD} &
            \textbf{CARS} & \textbf{MNIST} & \textbf{SUN397} & \textbf{AVG ($\Delta$Acc)} \\
        \midrule
            $\theta_B$ \textit{zero-shot} & \multicolumn{1}{c}{--} & \multicolumn{1}{c}{--}
                & 72.51 & 67.73 & 58.55 & 72.54 & 66.37 & 93.02 & 86.64 & 73.55 & 73.86 \deltazero \\
            $\theta_A$ \textit{fine-tune} & \multicolumn{1}{c}{--} & \multicolumn{1}{c}{--}
                & 99.26 & 97.75 & 98.76 & 98.85 & 83.63 & 92.62 & 99.66 & 76.72 & 93.41 \deltapos{19.55} \\
            $\theta_B$ \textit{fine-tune} & \multicolumn{1}{c}{--} & \multicolumn{1}{c}{--}
                & 99.38 & 98.20 & 99.00 & 99.22 & 84.75 & 94.76 & 99.79 & 79.87 & 94.37 \deltapos{20.51} \\
        \midrule
            \multirow{15}{*}{Theseus}\
                & Block Extension & \multirow{5}{*}{1}
                    & 73.09 & 70.68 & 59.51 & 72.54 & 66.37 & 93.05 & 90.37 & 73.50 & 74.89 \deltapos{1.03} \\
                & Random &
                    & 72.63 & 68.18 & 59.05 & 72.54 & 66.84 & 93.02 & 87.94 & 73.68 & 74.24 \deltapos{0.38} \\
                & Kernel &
                    & 72.80 & 73.33 & 65.45 & 72.70 & 66.37 & 93.05 & 92.50 & 73.59 & 76.22 \deltapos{2.36} \\
                & Nearest Depth &
                    & 72.22 & 74.74 & 72.46 & 73.17 & 66.67 & 93.02 & 92.53 & 73.60 & 77.30 \deltapos{3.44} \\
                & \ourcell{OTLA} & \ourcell{}
                    & \ourcell{78.89} & \ourcell{78.35} & \ourcell{75.80} & \ourcell{74.37} & \ourcell{67.02} & \ourcell{93.01} & \ourcell{94.76} & \ourcell{73.85} & \ourcell{\textbf{79.51 \deltapos{5.64}}} \\
            \cmidrule(lr){2-12}
                & Block Extension & \multirow{5}{*}{5}
                    & 72.59 & 70.93 & 63.59 & 73.81 & 66.55 & 93.01 & 90.96 & 73.60 & 75.63 \deltapos{1.77} \\
                & Random &
                    & 74.20 & 68.58 & 62.30 & 72.56 & 66.61 & 93.01 & 88.90 & 73.75 & 74.99 \deltapos{1.13} \\
                & Kernel &
                    & 79.67 & 73.79 & 65.65 & 72.86 & 66.78 & 92.99 & 90.69 & 74.21 & 77.08 \deltapos{3.22} \\
                & Nearest Depth &
                    & 84.81 & 74.91 & 73.27 & 75.70 & 70.39 & 93.01 & 92.67 & 73.81 & 79.82 \deltapos{5.96} \\
                & \ourcell{OTLA} & \ourcell{}
                    & \ourcell{88.60} & \ourcell{81.70} & \ourcell{75.91} & \ourcell{75.17} & \ourcell{66.84} & \ourcell{93.04} & \ourcell{95.17} & \ourcell{73.60} & \ourcell{\textbf{81.25 \deltapos{7.39}}} \\
            \cmidrule(lr){2-12}
                & Block Extension & \multirow{5}{*}{10}
                    & 73.09 & 69.94 & 63.68 & 72.79 & 66.43 & 93.02 & 88.82 & 73.54 & 75.16 \deltapos{1.30} \\
                & Random &
                    & 78.27 & 70.12 & 61.77 & 72.73 & 68.50 & 93.02 & 89.43 & 74.23 & 76.01 \deltapos{2.15} \\
                & Kernel &
                    & 82.55 & 84.70 & 70.49 & 74.62 & 69.27 & 93.04 & 96.68 & 74.19 & 80.69 \deltapos{6.83} \\
                & Nearest Depth &
                    & 87.61 & 76.46 & 74.34 & 74.66 & 70.98 & 92.99 & 96.08 & 73.92 & 80.88 \deltapos{7.02} \\
                & \ourcell{OTLA} & \ourcell{}
                    & \ourcell{89.14} & \ourcell{85.08} & \ourcell{77.25} & \ourcell{76.07} & \ourcell{71.63} & \ourcell{92.99} & \ourcell{96.07} & \ourcell{73.98} & \ourcell{\textbf{82.78 \deltapos{8.92}}} \\
        \midrule
            \multirow{15}{*}{BiCo}
                & Block Extension & \multirow{5}{*}{1}
                    & 76.67 & 74.53 & 73.38 & 72.58 & 68.79 & 93.02 & 97.03 & 73.74 & 78.72 \deltapos{4.86} \\
                & Random &
                    & 76.83 & 69.05 & 78.16 & 79.42 & 68.62 & 93.22 & 96.89 & 73.78 & 79.49 \deltapos{5.63} \\
                & Kernel &
                    & 79.14 & 75.04 & 78.16 & 79.58 & 71.99 & 93.09 & 97.82 & 74.09 & 81.11 \deltapos{7.25} \\
                & Nearest Depth &
                    & 80.86 & 78.09 & 79.19 & 79.93 & 70.86 & 93.13 & 97.83 & 73.68 & 81.70 \deltapos{7.84} \\
                & \ourcell{OTLA} & \ourcell{}
                    & \ourcell{81.73} & \ourcell{77.76} & \ourcell{78.68} & \ourcell{80.00} & \ourcell{72.70} & \ourcell{93.08} & \ourcell{97.89} & \ourcell{74.56} & \ourcell{\textbf{82.05 \deltapos{8.18}}} \\
            \cmidrule(lr){2-12}
                & Block Extension & \multirow{5}{*}{5}
                    & 88.97 & 72.86 & 82.90 & 80.30 & 74.47 & 93.08 & 97.91 & 73.74 & 83.03 \deltapos{9.17} \\
                & Random &
                    & 90.62 & 81.28 & 84.36 & 83.92 & 74.82 & 93.64 & 98.18 & 74.39 & 85.15 \deltapos{11.29} \\
                & Kernel &
                    & 92.76 & 83.42 & 86.22 & 85.43 & 77.13 & 93.64 & 98.87 & 73.64 & 86.39 \deltapos{12.53} \\
                & Nearest Depth &
                    & 91.03 & 86.49 & 87.07 & 85.73 & 78.01 & 93.42 & 98.78 & 75.28 & 86.98 \deltapos{13.12} \\
                & \ourcell{OTLA} & \ourcell{}
                    & \ourcell{91.77} & \ourcell{86.14} & \ourcell{87.07} & \ourcell{85.01} & \ourcell{78.55} & \ourcell{93.62} & \ourcell{98.86} & \ourcell{75.40} & \ourcell{\textbf{87.05 \deltapos{13.18}}} \\
            \cmidrule(lr){2-12}
                & Block Extension & \multirow{5}{*}{10}
                    & 73.70 & 73.71 & 71.43 & 73.12 & 66.90 & 93.19 & 98.38 & 73.60 & 78.00 \deltapos{4.14} \\
                & Random &
                    & 91.52 & 83.38 & 86.53 & 84.60 & 76.77 & 93.63 & 98.37 & 73.96 & 86.10 \deltapos{12.24} \\
                & Kernel &
                    & 89.14 & 88.55 & 87.26 & 84.86 & 79.79 & 93.60 & 98.22 & 75.27 & 87.09 \deltapos{13.23} \\
                & Nearest Depth &
                    & 88.72 & 89.12 & 87.93 & 84.96 & 80.67 & 93.56 & 98.77 & 75.43 & 87.39 \deltapos{13.53} \\
                & \ourcell{OTLA} & \ourcell{}
                    & \ourcell{91.48} & \ourcell{91.06} & \ourcell{88.57} & \ourcell{87.37} & \ourcell{81.86} & \ourcell{93.67} & \ourcell{98.88} & \ourcell{75.81} & \ourcell{\textbf{88.59 \deltapos{14.72}}} \\
        \bottomrule
    \end{tabular}}
\end{table*}

\begin{table*}[t]
\caption{\textbf{Scalability: ViT-B/16 $\rightarrow$ ViT-H/14.}
Test accuracy (\%) for task-vector transport from a ViT-B/16 source $\theta_A$ to a ViT-H/14 target $\theta_B$, both pre-trained on \texttt{LAION-2B}, under simultaneous depth and width mismatches. Results compare layer matching strategies within Theseus and BiCo for alignment budgets $\mathcal{B}\in\{1,5,10\}$. AVG is the unweighted mean across the eight tasks; $\Delta$Acc is the improvement in percentage points over the zero-shot target. Bold denotes the highest available average within each method and budget, selected before rounding. A dash indicates missing results.}
\label{tab:scalability_b16_to_h14}
\centering
\resizebox{\linewidth}{!}{
    \begin{tabular}{llc *{9}{c}}
        \toprule
            \textbf{Model} & \textbf{Layer Matching} & $\mathcal{B}$ & \textbf{EUROSAT} & \textbf{SVHN} & \textbf{GTSRB} & \textbf{RESISC45} & \textbf{DTD} & \textbf{CARS} & \textbf{MNIST} & \textbf{SUN397} & \textbf{AVG ($\Delta$Acc)} \\
        \midrule
            $\theta_B$ \textit{zero-shot} & \multicolumn{1}{c}{--} & \multicolumn{1}{c}{--}
                & 71.93 & 52.41 & 58.41 & 75.73 & 68.03 & 93.45 & 72.76 & 75.03 & 70.97 \deltazero \\
            $\theta_A$ \textit{fine-tune} & \multicolumn{1}{c}{--} & \multicolumn{1}{c}{--}
                & 98.64 & 97.49 & 98.68 & 98.59 & 83.04 & 87.92 & 99.43 & 76.96 & 92.59 \deltapos{21.63} \\
            $\theta_B$ \textit{fine-tune} & \multicolumn{1}{c}{--} & \multicolumn{1}{c}{--}
                & 98.93 & 98.19 & 99.26 & 97.35 & 85.82 & 95.81 & 99.68 & 82.95 & 94.75 \deltapos{23.78} \\
        \midrule
            \multirow{15}{*}{Theseus}
                & Block Extension & \multirow{5}{*}{1}
                    & 72.02 & 60.25 & 58.89 & 75.73 & 68.03 & 93.38 & 73.14 & 75.00 & 72.06 \deltapos{1.09} \\
                & Random & 
                    & 71.89 & 54.30 & 58.65 & 75.86 & 68.14 & 93.31 & 82.47 & 74.93 & 72.45 \deltapos{1.48} \\
                & Kernel &
                    & 76.38 & 74.32 & 62.56 & 76.49 & 68.03 & 93.42 & 80.12 & 75.12 & 75.81 \deltapos{4.84} \\
                & Nearest Depth &
                    & 73.74 & 62.58 & 64.42 & 76.24 & 68.32 & 93.56 & 82.81 & 75.09 & 74.60 \deltapos{3.63} \\
                & \ourcell{OTLA} & \ourcell{}
                    & \ourcell{74.20} & \ourcell{74.93} & \ourcell{68.68} & \ourcell{77.28} & \ourcell{68.44} & \ourcell{93.60} & \ourcell{83.91} & \ourcell{75.11} & \ourcell{\textbf{77.02 \deltapos{6.05}}} \\
            \cmidrule(lr){2-12}
                & Block Extension & \multirow{5}{*}{5}
                    & 73.29 & 53.96 & 59.73 & 75.86 & 68.09 & 93.42 & 74.30 & 75.00 & 71.71 \deltapos{0.74} \\
                & Random &
                    & 72.47 & 56.36 & 59.65 & 76.54 & 68.14 & 93.46 & 81.31 & 75.06 & 72.88 \deltapos{1.91} \\
                & Kernel &
                    & 76.46 & 75.34 & 62.97 & 78.02 & 69.44 & 93.53 & 87.79 & 75.26 & 77.35 \deltapos{6.39} \\
                & Nearest Depth & 
                    & 73.70 & 64.76 & 64.22 & 77.74 & 69.44 & 93.42 & 80.20 & 75.27 & 74.85 \deltapos{3.88} \\
                & \ourcell{OTLA} & \ourcell{}
                    & \ourcell{75.60} & \ourcell{80.20} & \ourcell{74.22} & \ourcell{79.08} & \ourcell{69.56} & \ourcell{93.06} & \ourcell{89.04} & \ourcell{75.19} & \ourcell{\textbf{79.50 \deltapos{8.53}}} \\
            \cmidrule(lr){2-12}
                & Block Extension & \multirow{5}{*}{10}
                    & 72.22 & 59.73 & 60.13 & 76.12 & 67.85 & 93.37 & 79.41 & 75.09 & 72.99 \deltapos{2.02} \\
                & Random &
                    & 73.74 & 58.31 & 58.89 & 77.02 & 67.44 & 93.45 & 79.81 & 75.16 & 72.98 \deltapos{2.01} \\
                & Kernel &
                    & 71.44 & 76.46 & 64.61 & 78.31 & 69.68 & 93.38 & 82.62 & 75.68 & 76.52 \deltapos{5.55} \\
                & Nearest Depth &
                    & 73.99 & 67.41 & 64.27 & 77.51 & 69.15 & 93.44 & 81.18 & 75.51 & 75.31 \deltapos{4.34} \\
                & \ourcell{OTLA} & \ourcell{}
                    & \ourcell{76.42} & \ourcell{77.90} & \ourcell{70.12} & \ourcell{80.51} & \ourcell{69.39} & \ourcell{93.30} & \ourcell{89.63} & \ourcell{75.72} & \ourcell{\textbf{79.12 \deltapos{8.16}}} \\
        \midrule
            \multirow{15}{*}{BiCo}
                & Block Extension & \multirow{5}{*}{1}
                    & 72.84 & 56.55 & 58.92 & 75.78 & 67.97 & 93.46 & 81.62 & 75.03 & 72.77 \deltapos{1.81} \\
                & Random & 
                    & 84.40 & 80.15 & 73.80 & 80.05 & 69.92 & 93.49 & 92.76 & 75.00 & 81.20 \deltapos{10.23} \\
                & Kernel &
                    & 83.17 & 80.83 & 75.34 & 79.26 & 69.98 & 93.49 & 93.61 & 75.38 & 81.38 \deltapos{10.41} \\
                & Nearest Depth &
                    & 84.16 & 81.15 & 76.34 & 79.75 & 70.69 & 93.28 & 93.83 & 75.52 & 81.84 \deltapos{10.87} \\
                & \ourcell{OTLA} & \ourcell{}
                    & \ourcell{83.66} & \ourcell{84.51} & \ourcell{79.02} & \ourcell{80.48} & \ourcell{73.46} & \ourcell{93.55} & \ourcell{96.03} & \ourcell{75.52} & \ourcell{\textbf{83.28 \deltapos{12.32}}} \\
            \cmidrule(lr){2-12}
                & Block Extension & \multirow{5}{*}{5}
                    & 73.99 & 56.28 & 58.58 & 75.86 & 68.03 & 93.52 & 84.91 & 75.03 & 73.27 \deltapos{2.31} \\
                & Random &
                    & 85.06 & 87.29 & 81.82 & 82.75 & 72.28 & 93.40 & 96.56 & 76.11 & 84.41 \deltapos{13.44} \\
                & Kernel &
                    & 85.72 & 88.13 & 82.93 & 83.17 & 74.47 & 93.56 & 96.67 & 76.12 & 85.10 \deltapos{14.13} \\
                & Nearest Depth &
                    & 86.21 & 88.14 & 84.09 & 84.27 & 73.52 & 93.26 & 97.09 & 76.05 & 85.33 \deltapos{14.36} \\
                & \ourcell{OTLA} & \ourcell{}
                    & \ourcell{86.42} & \ourcell{90.47} & \ourcell{86.02} & \ourcell{85.96} & \ourcell{78.19} & \ourcell{93.63} & \ourcell{97.69} & \ourcell{76.60} & \ourcell{\textbf{86.87 \deltapos{15.91}}} \\
            \cmidrule(lr){2-12}
                & Block Extension & \multirow{5}{*}{10}
                    & 81.69 & 63.97 & 61.93 & 79.72 & 68.09 & 93.44 & 89.46 & 75.16 & 76.68 \deltapos{5.71} \\
                & Random &
                    & 90.95 & 88.34 & 85.97 & 85.64 & 77.66 & 93.59 & 95.66 & 76.17 & 86.75 \deltapos{15.78} \\
                & Kernel &
                    & 90.06 & 91.05 & 85.42 & 86.72 & 77.25 & 93.38 & 97.97 & 76.84 & 87.33 \deltapos{16.36} \\
                & Nearest Depth &
                    & 90.45 & 90.23 & 85.89 & 86.88 & 78.50 & 93.60 & 97.76 & 76.45 & 87.47 \deltapos{16.50} \\
                & \ourcell{OTLA} & \ourcell{}
                    & \ourcell{90.21} & \ourcell{92.14} & \ourcell{88.20} & \ourcell{86.93} & \ourcell{80.38} & \ourcell{93.60} & \ourcell{97.78} & \ourcell{77.61} & \ourcell{\textbf{88.35 \deltapos{17.38}}} \\
        \bottomrule
    \end{tabular}}
\end{table*}

\begin{table*}[t]
\caption{\textbf{Scalability: L/14 to B/16} Task-vector transport from a ViT-L/14 model to a ViT-B/16 model, both pre-trained on \texttt{DataComp-XL}. This setting involves simultaneous depth and width mismatches. Results are reported for different alignment budgets $\mathcal{B}$. $\Delta$Acc denotes the average accuracy improvement over the zero-shot baseline of model $\theta_B$.}
\label{tab:scalability_l14_to_b16}
\centering
\resizebox{\linewidth}{!}{
    \begin{tabular}{lll *{9}{c}}
        \toprule
            \textbf{Model} & \textbf{Layer Matching} & \multicolumn{1}{c}{$\mathcal{B}$} &
            \textbf{EUROSAT} & \textbf{SVHN} & \textbf{GTSRB} & \textbf{RESISC45} & \textbf{DTD} &
            \textbf{CARS} & \textbf{MNIST} & \textbf{SUN397} & \textbf{AVG ($\Delta$Acc)} \\
        \midrule
            $\theta_B$ \textit{zero-shot} & \multicolumn{1}{c}{--} & \multicolumn{1}{c}{--}
                & 55.88 & 62.58 & 55.21 & 69.19 & 57.45 & 88.88 & 76.48 & 70.01 & 66.96 \deltazero \\
            $\theta_A$ \textit{fine-tune} & \multicolumn{1}{c}{--} & \multicolumn{1}{c}{--}
                & 99.38 & 98.20 & 99.00 & 99.22 & 84.75 & 94.76 & 99.79 & 79.87 & 94.37 \deltapos{27.41} \\
            $\theta_B$ \textit{fine-tune} & \multicolumn{1}{c}{--} & \multicolumn{1}{c}{--}
                & 99.26 & 97.75 & 98.76 & 98.85 & 83.63 & 92.62 & 99.66 & 76.72 & 93.41 \deltapos{26.45} \\
        \midrule
            \multirow{15}{*}{Theseus}\
                & Block Extension & \multirow{5}{*}{1}
                    & \multicolumn{1}{c}{--} & \multicolumn{1}{c}{--} & \multicolumn{1}{c}{--} & \multicolumn{1}{c}{--} &
                    \multicolumn{1}{c}{--} & \multicolumn{1}{c}{--} & \multicolumn{1}{c}{--} & \multicolumn{1}{c}{--} & \multicolumn{1}{c}{--} \\
                & Random &
                    & 55.97 & 62.64 & 55.27 & 69.07 & 57.57 & 88.88 & 76.88 & 69.97 & 67.03 \deltapos{0.07} \\
                & Kernel &
                    & 67.45 & 71.61 & 61.51 & 70.32 & 58.16 & 89.17 & 87.64 & 70.09 & 71.99 \deltapos{5.03} \\
                & Nearest Depth &
                    & 67.61 & 72.42 & 60.75 & 69.58 & 59.57 & 88.46 & 84.02 & 70.25 & 71.58 \deltapos{4.62} \\
                & \ourcell{OTLA} & \ourcell{}
                    & \ourcell{63.37} & \ourcell{77.45} & \ourcell{60.76} & \ourcell{70.02} & \ourcell{57.92} & \ourcell{88.48} & \ourcell{89.56} & \ourcell{70.03} & \ourcell{\textbf{72.20 \deltapos{5.24}}} \\
            \cmidrule(lr){2-12}
                & Block Extension & \multirow{5}{*}{5}
                    & \multicolumn{1}{c}{--} & \multicolumn{1}{c}{--} & \multicolumn{1}{c}{--} & \multicolumn{1}{c}{--} &
                    \multicolumn{1}{c}{--} & \multicolumn{1}{c}{--} & \multicolumn{1}{c}{--} & \multicolumn{1}{c}{--} & \multicolumn{1}{c}{--} \\
                & Random &
                    & 58.02 & 62.64 & 55.70 & 69.52 & 57.51 & 88.97 & 80.91 & 70.09 & 67.92 \deltapos{0.96} \\
                & Kernel &
                    & 71.98 & 72.44 & 65.63 & 71.27 & 60.52 & 89.14 & 87.40 & 70.29 & 73.58 \deltapos{6.62} \\
                & Nearest Depth &
                    & 68.60 & 71.97 & 62.58 & 70.37 & 62.00 & 89.08 & 86.01 & 70.22 & 72.60 \deltapos{5.64} \\
                & \ourcell{OTLA} & \ourcell{}
                    & \ourcell{71.07} & \ourcell{78.62} & \ourcell{60.87} & \ourcell{70.79} & \ourcell{61.17} & \ourcell{89.15} & \ourcell{89.03} & \ourcell{70.21} & \ourcell{\textbf{73.86 \deltapos{6.90}}} \\
            \cmidrule(lr){2-12}
                & Block Extension & \multirow{5}{*}{10}
                    & \multicolumn{1}{c}{--} & \multicolumn{1}{c}{--} & \multicolumn{1}{c}{--} & \multicolumn{1}{c}{--} &
                    \multicolumn{1}{c}{--} & \multicolumn{1}{c}{--} & \multicolumn{1}{c}{--} & \multicolumn{1}{c}{--} & \multicolumn{1}{c}{--} \\
                & Random &
                    & 56.34 & 62.96 & 56.00 & 69.82 & 57.57 & 88.82 & 80.96 & 70.25 & 67.84 \deltapos{0.88} \\
                & Kernel &
                    & 69.18 & 70.92 & 65.66 & 71.48 & 59.63 & 89.24 & 87.34 & 70.31 & 72.97 \deltapos{6.01} \\
                & Nearest Depth &
                    & 68.44 & 70.64 & 62.73 & 70.62 & 61.82 & 88.85 & 86.06 & 70.10 & 72.41 \deltapos{5.45} \\
                & \ourcell{OTLA} & \ourcell{}
                    & \ourcell{76.83} & \ourcell{79.65} & \ourcell{62.93} & \ourcell{71.92} & \ourcell{60.34} & \ourcell{88.99} & \ourcell{87.97} & \ourcell{70.41} & \ourcell{\textbf{74.88 \deltapos{7.92}}} \\
        \midrule
            \multirow{15}{*}{BiCo}
                & Block Extension & \multirow{5}{*}{1}
                    & \multicolumn{1}{c}{--} & \multicolumn{1}{c}{--} & \multicolumn{1}{c}{--} & \multicolumn{1}{c}{--} &
                    \multicolumn{1}{c}{--} & \multicolumn{1}{c}{--} & \multicolumn{1}{c}{--} & \multicolumn{1}{c}{--} & \multicolumn{1}{c}{--} \\
                & Random &
                    & 71.23 & 67.14 & 69.69 & 71.31 & 58.69 & 88.90 & 88.72 & 69.99 & 73.21 \deltapos{6.25} \\
                & Kernel &
                    & 71.32 & 68.29 & 70.93 & 72.10 & 58.22 & 88.89 & 90.96 & 70.01 & 73.84 \deltapos{6.88} \\
                & Nearest Depth &
                    & 73.13 & 68.89 & 71.34 & 73.09 & 59.52 & 88.95 & 92.72 & 70.23 & 74.73 \deltapos{7.77} \\
                & \ourcell{OTLA} & \ourcell{}
                    & \ourcell{73.62} & \ourcell{73.45} & \ourcell{75.56} & \ourcell{75.45} & \ourcell{62.71} & \ourcell{88.92} & \ourcell{95.12} & \ourcell{70.23} & \ourcell{\textbf{76.88 \deltapos{9.92}}} \\
            \cmidrule(lr){2-12}
                & Block Extension & \multirow{5}{*}{5}
                    & \multicolumn{1}{c}{--} & \multicolumn{1}{c}{--} & \multicolumn{1}{c}{--} & \multicolumn{1}{c}{--} &
                    \multicolumn{1}{c}{--} & \multicolumn{1}{c}{--} & \multicolumn{1}{c}{--} & \multicolumn{1}{c}{--} & \multicolumn{1}{c}{--} \\
                & Random &
                    & 80.78 & 72.85 & 77.05 & 75.47 & 64.30 & 88.82 & 92.87 & 70.22 & 77.79 \deltapos{10.83} \\
                & Kernel &
                    & 82.22 & 76.82 & 77.63 & 77.18 & 60.64 & 88.93 & 93.99 & 70.48 & 78.49 \deltapos{11.53} \\
                & Nearest Depth &
                    & 83.17 & 79.29 & 79.04 & 78.80 & 66.31 & 89.06 & 94.78 & 70.63 & 80.13 \deltapos{13.17} \\
                & \ourcell{OTLA} & \ourcell{}
                    & \ourcell{86.71} & \ourcell{83.81} & \ourcell{80.84} & \ourcell{80.11} & \ourcell{69.50} & \ourcell{88.95} & \ourcell{97.30} & \ourcell{70.92} & \ourcell{\textbf{82.27 \deltapos{15.31}}} \\
            \cmidrule(lr){2-12}
                & Block Extension & \multirow{5}{*}{10}
                    & \multicolumn{1}{c}{--} & \multicolumn{1}{c}{--} & \multicolumn{1}{c}{--} & \multicolumn{1}{c}{--} &
                    \multicolumn{1}{c}{--} & \multicolumn{1}{c}{--} & \multicolumn{1}{c}{--} & \multicolumn{1}{c}{--} & \multicolumn{1}{c}{--} \\
                & Random &
                    & 87.86 & 79.24 & 82.26 & 78.10 & 66.78 & 87.85 & 97.17 & 71.13 & 81.30 \deltapos{14.34} \\
                & Kernel &
                    & 83.58 & 81.75 & 81.05 & 77.62 & 66.67 & 89.03 & 95.16 & 70.90 & 80.72 \deltapos{13.76} \\
                & Nearest Depth &
                    & 84.61 & 84.06 & 82.19 & 79.47 & 67.91 & 89.13 & 95.71 & 70.86 & 81.74 \deltapos{14.78} \\
                & \ourcell{OTLA} & \ourcell{}
                    & \ourcell{89.42} & \ourcell{86.03} & \ourcell{83.58} & \ourcell{82.05} & \ourcell{71.39} & \ourcell{89.01} & \ourcell{97.63} & \ourcell{71.60} & \ourcell{\textbf{83.84 \deltapos{16.88}}} \\
        \bottomrule
    \end{tabular}}
\end{table*}

\begin{table*}[t]
\caption{\textbf{Scalability: H/14 to B/16} Task-vector transport from a ViT-H/14 model to a ViT-B/16 model, both pre-trained on \texttt{Laion-2b}. This setting involves simultaneous depth and width mismatches. Results are reported for different alignment budgets $\mathcal{B}$. $\Delta$Acc denotes the average accuracy improvement over the zero-shot baseline of model $\theta_B$.}
\label{tab:scalability_h14_to_b16}
\centering
\resizebox{\linewidth}{!}{
    \begin{tabular}{lll *{9}{c}}
        \toprule
            \textbf{Model} & \textbf{Layer Matching} & \multicolumn{1}{c}{$\mathcal{B}$} &
            \textbf{EUROSAT} & \textbf{SVHN} & \textbf{GTSRB} & \textbf{RESISC45} & \textbf{DTD} &
            \textbf{CARS} & \textbf{MNIST} & \textbf{SUN397} & \textbf{AVG ($\Delta$Acc)} \\
        \midrule
            $\theta_B$ \textit{zero-shot} & \multicolumn{1}{c}{--} & \multicolumn{1}{c}{--}
                & 52.72 & 50.16 & 48.13 & 67.88 & 56.80 & 88.38 & 65.80 & 70.20 & 62.51 \deltazero \\
            $\theta_A$ \textit{fine-tune} & \multicolumn{1}{c}{--} & \multicolumn{1}{c}{--}
                & 98.93 & 98.19 & 99.26 & 97.35 & 85.82 & 95.81 & 99.68 & 82.95 & 94.75 \deltapos{32.24} \\
            $\theta_B$ \textit{fine-tune} & \multicolumn{1}{c}{--} & \multicolumn{1}{c}{--}
                & 98.64 & 97.49 & 98.68 & 98.59 & 83.04 & 87.92 & 99.43 & 76.96 & 92.59 \deltapos{30.08} \\
        \midrule
            \multirow{15}{*}{Theseus}
                & Block Extension & \multirow{5}{*}{1}
                    & \multicolumn{1}{c}{--} & \multicolumn{1}{c}{--} & \multicolumn{1}{c}{--} & \multicolumn{1}{c}{--} &
                    \multicolumn{1}{c}{--} & \multicolumn{1}{c}{--} & \multicolumn{1}{c}{--} & \multicolumn{1}{c}{--} & \multicolumn{1}{c}{--} \\
                & Random &
                    & 54.94 & 49.81 & 48.32 & 68.06 & 56.44 & 88.37 & 71.03 & 70.22 & 63.40 \deltapos{0.89} \\
                & Kernel &
                    & 53.58 & 56.09 & 48.17 & 67.83 & 56.15 & 88.32 & 79.00 & 70.38 & 64.94 \deltapos{2.43} \\
                & Nearest Depth &
                    & 50.91 & 56.23 & 48.17 & 68.02 & 55.38 & 88.30 & 78.94 & 70.25 & 64.52 \deltapos{2.01} \\
                & \ourcell{OTLA} & \ourcell{}
                    & \ourcell{56.21} & \ourcell{60.35} & \ourcell{54.55} & \ourcell{68.15} & \ourcell{56.56} & \ourcell{88.41} & \ourcell{75.59} & \ourcell{70.22} & \ourcell{\textbf{66.26 \deltapos{3.75}}} \\
            \cmidrule(lr){2-12}
                & Block Extension & \multirow{5}{*}{5}
                    & \multicolumn{1}{c}{--} & \multicolumn{1}{c}{--} & \multicolumn{1}{c}{--} & \multicolumn{1}{c}{--} &
                    \multicolumn{1}{c}{--} & \multicolumn{1}{c}{--} & \multicolumn{1}{c}{--} & \multicolumn{1}{c}{--} & \multicolumn{1}{c}{--} \\
                & Random &
                    & 56.42 & 54.85 & 48.79 & 68.48 & 56.91 & 88.30 & 76.58 & 70.13 & 65.06 \deltapos{2.55} \\
                & Kernel &
                    & 53.13 & 55.69 & 51.82 & 68.73 & 56.56 & 88.38 & 74.70 & 70.65 & 64.96 \deltapos{2.45} \\
                & Nearest Depth &
                    & 52.63 & 53.62 & 53.80 & 69.10 & 56.32 & 88.32 & 69.23 & 70.47 & 64.19 \deltapos{1.68} \\
                & \ourcell{OTLA} & \ourcell{}
                    & \ourcell{57.98} & \ourcell{63.22} & \ourcell{52.56} & \ourcell{69.61} & \ourcell{57.80} & \ourcell{88.37} & \ourcell{65.34} & \ourcell{70.38} & \ourcell{\textbf{65.66 \deltapos{3.15}}} \\
            \cmidrule(lr){2-12}
                & Block Extension & \multirow{5}{*}{10}
                    & \multicolumn{1}{c}{--} & \multicolumn{1}{c}{--} & \multicolumn{1}{c}{--} & \multicolumn{1}{c}{--} &
                    \multicolumn{1}{c}{--} & \multicolumn{1}{c}{--} & \multicolumn{1}{c}{--} & \multicolumn{1}{c}{--} & \multicolumn{1}{c}{--} \\
                & Random &
                    & 54.86 & 57.03 & 48.94 & 68.02 & 56.62 & 88.21 & 77.06 & 69.34 & 65.01 \deltapos{2.50} \\
                & Kernel &
                    & 53.13 & 59.93 & 54.75 & 68.36 & 56.74 & 88.34 & 82.13 & 70.80 & 66.77 \deltapos{4.26} \\
                & Nearest Depth &
                    & 53.70 & 56.02 & 54.17 & 68.89 & 56.62 & 88.32 & 79.33 & 70.60 & 65.96 \deltapos{3.45} \\
                & \ourcell{OTLA} & \ourcell{}
                    & \ourcell{58.72} & \ourcell{68.12} & \ourcell{51.47} & \ourcell{70.02} & \ourcell{58.63} & \ourcell{88.34} & \ourcell{82.84} & \ourcell{70.14} & \ourcell{\textbf{68.54 \deltapos{6.03}}} \\
        \midrule
            \multirow{15}{*}{BiCo}
                & Block Extension & \multirow{5}{*}{1}
                    & \multicolumn{1}{c}{--} & \multicolumn{1}{c}{--} & \multicolumn{1}{c}{--} & \multicolumn{1}{c}{--} &
                    \multicolumn{1}{c}{--} & \multicolumn{1}{c}{--} & \multicolumn{1}{c}{--} & \multicolumn{1}{c}{--} & \multicolumn{1}{c}{--} \\
                & Random &
                    & 74.36 & 64.51 & 69.32 & 69.68 & 56.80 & 88.42 & 89.40 & 70.30 & 72.85 \deltapos{10.34} \\
                & Kernel &
                    & 68.07 & 65.85 & 68.86 & 70.58 & 56.32 & 88.41 & 90.41 & 70.53 & 72.38 \deltapos{9.87} \\
                & Nearest Depth &
                    & 67.45 & 67.15 & 70.08 & 70.49 & 56.68 & 88.45 & 90.29 & 70.50 & 72.64 \deltapos{10.13} \\
                & \ourcell{OTLA} & \ourcell{}
                    & \ourcell{73.37} & \ourcell{65.70} & \ourcell{73.13} & \ourcell{72.86} & \ourcell{59.10} & \ourcell{88.53} & \ourcell{92.66} & \ourcell{70.55} & \ourcell{\textbf{74.49 \deltapos{11.98}}} \\
            \cmidrule(lr){2-12}
                & Block Extension & \multirow{5}{*}{5}
                    & \multicolumn{1}{c}{--} & \multicolumn{1}{c}{--} & \multicolumn{1}{c}{--} & \multicolumn{1}{c}{--} &
                    \multicolumn{1}{c}{--} & \multicolumn{1}{c}{--} & \multicolumn{1}{c}{--} & \multicolumn{1}{c}{--} & \multicolumn{1}{c}{--} \\
                & Random &
                    & 81.07 & 81.69 & 74.46 & 73.76 & 60.46 & 88.39 & 93.90 & 70.53 & 78.03 \deltapos{15.52} \\
                & Kernel &
                    & 74.65 & 82.14 & 74.93 & 75.73 & 59.69 & 88.48 & 94.60 & 71.12 & 77.67 \deltapos{15.16} \\
                & Nearest Depth &
                    & 79.84 & 83.41 & 77.04 & 76.19 & 61.88 & 88.53 & 95.43 & 70.89 & 79.15 \deltapos{16.64} \\
                & \ourcell{OTLA} & \ourcell{}
                    & \ourcell{85.06} & \ourcell{81.33} & \ourcell{79.96} & \ourcell{81.08} & \ourcell{68.20} & \ourcell{88.48} & \ourcell{95.77} & \ourcell{71.59} & \ourcell{\textbf{81.43 \deltapos{18.92}}} \\
            \cmidrule(lr){2-12}
                & Block Extension & \multirow{5}{*}{10}
                    & \multicolumn{1}{c}{--} & \multicolumn{1}{c}{--} & \multicolumn{1}{c}{--} & \multicolumn{1}{c}{--} &
                    \multicolumn{1}{c}{--} & \multicolumn{1}{c}{--} & \multicolumn{1}{c}{--} & \multicolumn{1}{c}{--} & \multicolumn{1}{c}{--} \\
                & Random &
                    & 82.67 & 81.61 & 74.51 & 73.26 & 61.82 & 88.52 & 94.87 & 70.50 & 78.47 \deltapos{15.96} \\
                & Kernel &
                    & 82.67 & 81.78 & 77.84 & 75.61 & 62.29 & 88.45 & 94.72 & 71.12 & 79.31 \deltapos{16.80} \\
                & Nearest Depth &
                    & 86.38 & 84.12 & 80.19 & 76.77 & 60.70 & 88.53 & 95.37 & 71.34 & 80.42 \deltapos{17.91} \\
                & \ourcell{OTLA} & \ourcell{}
                    & \ourcell{89.42} & \ourcell{85.00} & \ourcell{82.99} & \ourcell{81.09} & \ourcell{68.91} & \ourcell{88.49} & \ourcell{95.98} & \ourcell{71.96} & \ourcell{\textbf{82.98 \deltapos{20.47}}} \\
        \bottomrule
    \end{tabular}}
\end{table*}

\end{appendices}

\end{document}